\documentclass{article}
\usepackage{arxiv}

\usepackage[utf8]{inputenc}
\usepackage[T1]{fontenc}
\usepackage[hyphens]{url}
\usepackage{amsmath,amssymb,amsthm}
\usepackage{bm}
\usepackage{graphicx}
\usepackage{booktabs}
\usepackage{multirow}
\usepackage{nicefrac}
\usepackage{microtype}
\usepackage{enumitem}
\usepackage{algorithm}
\usepackage{algorithmic}
\usepackage[numbers,sort&compress]{natbib}
\usepackage{xcolor}
\usepackage[most]{tcolorbox}
\usepackage{etoc}
\usepackage[colorlinks=true,linkcolor=blue!60!black,citecolor=blue!60!black,urlcolor=blue!60!black]{hyperref}
\usepackage[capitalize,noabbrev,nameinlink]{cleveref}

\newcommand{\vx}{\mathbf{x}}
\newcommand{\vy}{\mathbf{y}}
\newcommand{\vz}{\mathbf{z}}
\newcommand{\vw}{\mathbf{w}}

\newcommand{\vv}{\mathbf{v}}
\newcommand{\va}{\mathbf{a}}
\newcommand{\vf}{\mathbf{f}}
\newcommand{\vm}{\mathbf{m}}
\newcommand{\vmu}{\bm{\mu}}
\newcommand{\veta}{\bm{\eta}}

\newcommand{\mK}{\mathbf{K}}
\newcommand{\mI}{\mathbf{I}}
\newcommand{\mL}{\mathbf{L}}

\newcommand{\mSigma}{\bm{\Sigma}}
\newcommand{\mB}{\mathbf{B}}

\newcommand{\cL}{\mathcal{L}}
\newcommand{\cJ}{\mathcal{J}}
\newcommand{\cH}{\mathcal{H}}
\newcommand{\cN}{\mathcal{N}}

\newcommand{\cE}{\mathcal{E}}

\newcommand{\cO}{\mathcal{O}}

\newcommand{\R}{\mathbb{R}}

\newcommand{\E}{\mathbb{E}}

\DeclareMathOperator{\Var}{Var}

\DeclareMathOperator{\KL}{KL}
\DeclareMathOperator{\tr}{tr}

\DeclareMathOperator{\Cat}{Cat}

\DeclareMathOperator{\softmax}{softmax}

\DeclareMathOperator{\TV}{TV}

\newcommand{\Dtotal}{D_{\mathrm{spec}}}
\newcommand{\Ra}{\mathrm{Ra}}
\renewcommand{\Pr}{\mathrm{Pr}}
\newcommand{\dif}{\mathrm{d}}

\newcommand{\norm}[1]{\lVert #1 \rVert}

\newcommand{\ms}[2]{\begin{tabular}[t]{@{}c@{}}#1\\[-2.5pt]{\tiny\color{black!55}#2}\end{tabular}}

\newtheorem{theorem}{Theorem}[section]
\newtheorem{proposition}[theorem]{Proposition}
\newtheorem{lemma}[theorem]{Lemma}
\newtheorem{corollary}[theorem]{Corollary}

\theoremstyle{remark}
\newtheorem{remark}[theorem]{Remark}
\theoremstyle{plain}
\usepackage{thmtools,thm-restate}

\tcbset{braidresult/.style={enhanced, colback=gray!8, frame hidden,
  boxrule=0pt, arc=0pt, outer arc=0pt, left=6pt, right=6pt, top=4pt, bottom=4pt,
  before skip=10pt, after skip=10pt}}
\makeatletter
\newcommand{\braidboxthm}[1]{%
  \expandafter\let\csname braid@orig@#1\expandafter\endcsname\csname #1\endcsname
  \expandafter\let\csname braid@orig@end#1\expandafter\endcsname\csname end#1\endcsname
  \expandafter\def\csname #1\endcsname{\begin{tcolorbox}[braidresult]\csname braid@orig@#1\endcsname}%
  \expandafter\def\csname end#1\endcsname{\csname braid@orig@end#1\endcsname\end{tcolorbox}}}
\makeatother
\braidboxthm{theorem}
\braidboxthm{proposition}
\braidboxthm{lemma}
\braidboxthm{corollary}

\renewcommand{\headeright}{}
\renewcommand{\undertitle}{}
\renewcommand{\shorttitle}{\textsc{BRAID}: Weaving Multiple Solution Branches in Multi-Modal PDEs}
\hypersetup{
  pdftitle={BRAID: Weaving Multiple Solution Branches in Multi-Modal PDEs},
  pdfauthor={Sawan Kumar, Souvik Chakraborty}
}

\title{\textsc{BRAID}: Weaving Multiple Solution Branches in Multi-Modal PDEs}

\author{
  Sawan Kumar\\
  Department of Applied Mechanics\\
  Indian Institute of Technology Delhi\\
  New Delhi, India\\
  \texttt{sawan.kumar@am.iitd.ac.in}
  \And
  Souvik Chakraborty\\
  Department of Applied Mechanics and\\
  Yardi School of Artificial Intelligence\\
  Indian Institute of Technology Delhi\\
  New Delhi, India\\
  \texttt{souvik@iitd.ac.in}
}
\date{}

\begin{document}

\maketitle
\etocdepthtag.toc{mtmain}

\begin{abstract}
Multi-modal PDEs induce a mixture-like distribution over solutions, because several isolated solution branches can satisfy the same governing equations under the same physical parameters. Standard physics-informed neural solvers, neural operators, and single-branch variational posteriors often fail in this setting, collapsing to one branch and underestimating uncertainty. We introduce \textsc{BRAID} (Branch-aware Amortized Inducing Diffusion), to our knowledge the first purely physics-informed, data-free variational framework for multi-modal PDEs. \textsc{BRAID} separates discrete branch uncertainty from continuous within-branch uncertainty by coupling a categorical branch posterior with a sparse GP latent over parameter--branch space and a diffusion bridge over whitened inducing variables. A spectral field decoder maps latent samples to continuous PDE solutions, and training uses only a physics Gibbs potential built from residual and boundary energies, with no supervised solution data.
Theoretically, under isolated-branch assumptions, we show that the low-temperature physics Gibbs target decomposes into branch-local Laplace components, implying a nonzero reverse-KL gap for single-branch variational families. We further derive the Girsanov path-space KL used for training and an entropy-regularized no-collapse bound. Across five benchmarks from 1D to 3D, a single amortized \textsc{BRAID} model recovers all target branches in every seed. PINN ensembles, uncertainty-aware PINNs, and a physics-informed neural operator instead converge to a single branch or to the trivial solution, and deflation misses branches even when started from reference fields.
\end{abstract}

\section{Introduction}\label{sec:intro}
A wide range of nonlinear partial differential equations of physical interest admit several coexisting steady-state solutions for the same parameter setting.
The Bratu equation undergoes a fold bifurcation that produces two distinct steady states for sub-critical forcing \citep{bratu1914equations,seydel2010practical}. Rayleigh--B\'enard convection above the critical Rayleigh number supports steady roll patterns of several wavelengths and orientations \citep{chandrasekhar1961hydrodynamic,bodenschatz2000recent}. The Allen--Cahn equation admits mirror pairs of transition-layer profiles, whose number grows as the interface narrows, in addition to the trivial saddle $u\!=\!0$ that traps gradient-based solvers \citep{allen1979microscopic}.
Mapping out which branches exist, characterizing them across parameter ranges, and quantifying their uncertainty is a central question of computational physics.
Yet we lack a method that offers \emph{(i)} amortized discovery of the coexisting branches across a parameter range, \emph{(ii)} per-branch uncertainty, and \emph{(iii)} training without labeled solution data.

\begin{figure}[t]
\centering
\includegraphics[width=\textwidth]{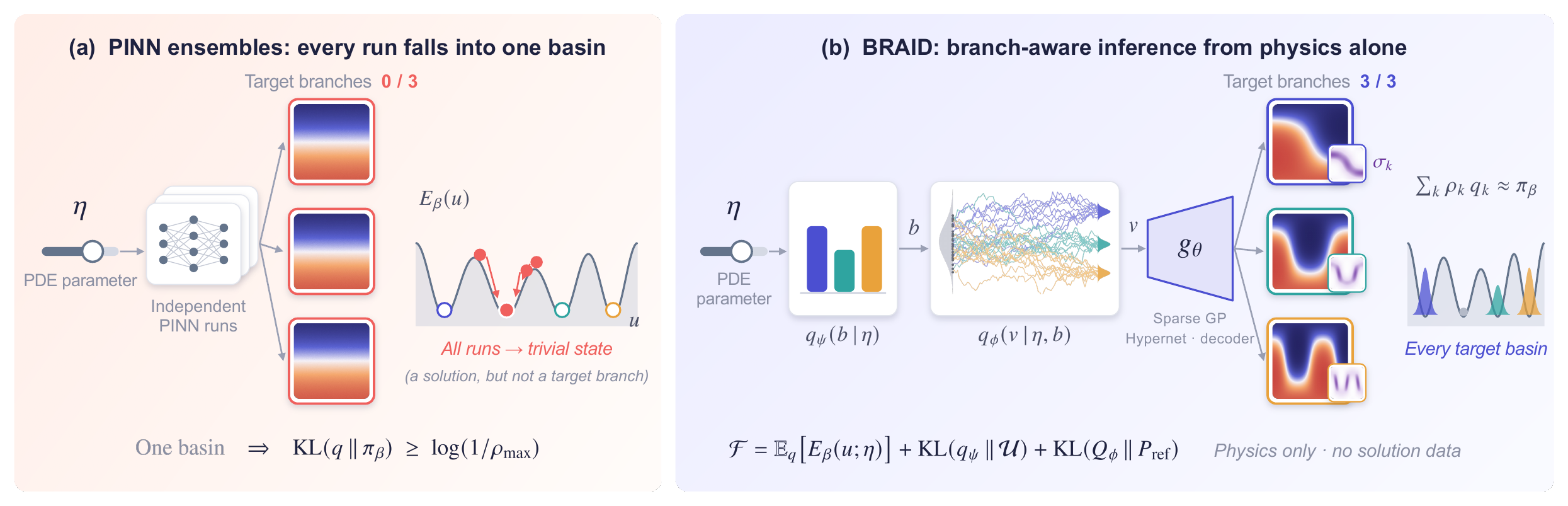}
\caption{%
\textbf{Overview of \textsc{BRAID}.}
\textbf{(a)}~Independent PINN runs collapse into a single basin of the physics energy (here, the trivial state).
\textbf{(b)}~\textsc{BRAID} couples a branch posterior with a branch-conditioned diffusion bridge, so that the mixture $\sum_k \rho_k q_k$ approximates the Gibbs target $\pi_\beta$ and recovers the target branches from physics alone.}
\label{fig:schematic}
\end{figure}

Existing methods each lack at least one of these properties.
Physics-informed neural networks (PINNs)~\citep{raissi2019physics} minimize a residual loss and produce a single deterministic solution. Ensembles often do not help, because independently initialized PINNs tend to converge to the same solution, frequently the trivial one, a behavior that \cref{app:proof_collapse} explains by basin attraction.
Bayesian PINNs \citep{yang2021bpinns} place a posterior over network weights, but high-dimensional weight-space inference scales poorly and can be miscalibrated \citep{psaros2023uncertainty}.
Classical deflation \citep{farrell2015deflation} discovers branches sequentially but provides no uncertainty estimates and requires a fresh solve at every parameter value.
Neural operators \citep{li2021fourier,lu2021deeponet} efficiently amortize parameter-to-solution maps but are functionally single-valued by construction.

A separate line of work, diffusion-based variational inference \citep{piriyakulkij2025ddvi}, uses a learned diffusion as the variational family. For deep GP regression, replacing the Gaussian family by the terminal marginal of a learned stochastic differential equation yields richer posteriors \citep{sparse_GP_DDVI,xu2025dbvi}.
Adapting this approach to multi-modal PDE inference, however, requires three ingredients that are absent from the regression setting: a discrete latent indexing the solution branches, a target measure expressed in terms of the PDE residual rather than data, and an amortization mechanism so that a single trained model covers an entire parameter range.

We contribute these three ingredients in a unified framework, \textsc{BRAID} (Branch-aware Amortized Inducing Diffusion).
Since no observations are available, we treat multi-modal PDE inference as the variational approximation of a Gibbs target measure whose energy is the squared PDE residual. As \cref{fig:schematic} shows, independently trained PINNs each settle into a single basin of this energy, whereas \textsc{BRAID} learns a distribution over branches and over the solutions within each branch, so that the resulting mixture covers every target basin.
Our contributions are:
\begin{enumerate}[leftmargin=*,nosep]
\item \textbf{A branch-aware variational family.}
We couple a categorical branch latent $b$ with a sparse GP over PDE parameters and branches, whose whitened inducing variables follow a learned diffusion bridge with an Ornstein--Uhlenbeck reference. A deep spectral decoder maps the GP outputs to solution fields (\cref{sec:method}).
\item \textbf{A tractable physics free energy.}
Treating the PDE residual as a Gibbs potential, we derive a variational free-energy objective consisting of a physics energy term, a closed-form categorical KL, and a Girsanov path-space upper bound whose initial KL is closed form and whose control energy is estimated along simulated bridge trajectories (\cref{prop:elbo}).
\item \textbf{Theoretical guarantees.}
We prove branch identifiability under a residual separation condition (\cref{prop:ident}) and a no-collapse bound that keeps every component weight positive at any stationary point of the objective (\cref{prop:nocollapse}). A posterior-consistency theorem shows that the variational minimizer approaches the exact $K$-component Gibbs target up to the bridge approximation error, with weights given by the branch-local Laplace approximation as $\beta\to\infty$ (\cref{thm:consistency}).
\item \textbf{Empirical validation.}
On five benchmarks from 1D to 3D (Bratu 1D and 2D, Allen--Cahn, and Rayleigh--B\'enard convection in 2D and 3D), a single amortized \textsc{BRAID} model recovers every target branch across each parameter range, in every seed. PINN ensembles, uncertainty-aware PINNs, and a physics-informed neural operator recover at most one branch per system, and deflation relies on reference fields to find the convection states (\cref{sec:experiments}).
\end{enumerate}

\section{Preliminaries}\label{sec:prelim}
In this section, we review the background that our method builds on: the Gibbs target induced by a multi-modal PDE, sparse variational and deep GPs with coordinate-based decoders, and diffusion-bridge variational families.

\subsection{Multi-modal PDEs and the Gibbs target measure}\label{sec:prelim:gibbs}

Throughout the paper, we consider multi-modal elliptic boundary-value problems
\begin{equation}\label{eq:pde}
\begin{aligned}
\mathcal{R}[u;\veta](\vx) &= 0, && \vx\in\Omega,\\
\mathcal{B}[u;\veta](\vx) &= 0, && \vx\in\partial\Omega,
\end{aligned}
\end{equation}
on a bounded domain $\Omega\subset\R^d$, where $\veta\in\cE\subset\R^p$ collects the parameters (material coefficients, forcing amplitudes, geometric descriptors).
For a fixed $\veta$, equation~\eqref{eq:pde} may admit $K\geq 1$ isolated solutions $\{u_k^{*}(\,\cdot\,;\veta)\}_{k=1}^K$.
The number of branches, their spatial structure, and their stability typically depend on $\veta$, giving rise to bifurcation diagrams \citep{seydel2010practical}.
In the absence of solution data, no likelihood is available.
The natural object of inference is instead the Gibbs (Boltzmann) target measure on the space of admissible fields,
\begin{equation}\label{eq:gibbs}
\pi_\beta(u\mid\veta) \;\propto\; \Pi(u)\,e^{-E_\beta(u;\veta)},
\end{equation}
with prior $\Pi$ over $u$ and the physics energy
\begin{equation}\label{eq:energy}
E_\beta(u;\veta) \;=\; \tfrac{\beta}{2}\norm{\mathcal{R}[u;\veta]}_{L^2(\Omega)}^2 + \tfrac{\gamma}{2}\norm{\mathcal{B}[u;\veta]}_{L^2(\partial\Omega)}^2,
\end{equation}
where $\beta,\gamma>0$ are inverse temperatures.
The measure~\eqref{eq:gibbs} concentrates on the zero set of $\mathcal{R}$ and $\mathcal{B}$ as $\beta\to\infty$ with $\gamma/\beta$ fixed, which, when the zero set is the disjoint union of $K$ isolated solutions, yields a $K$-component mixture (made precise in \cref{sec:theory}).
The Gibbs measure~\eqref{eq:gibbs} therefore takes the place of the posterior, and standard variational machinery applies once $-\log\pi_\beta$ is read as a Gibbs energy rather than a negative log-likelihood.
We use the term \emph{physics potential} for $\log\pi_\beta(u\mid\veta) + \mathrm{const}$ throughout.

\subsection{Sparse variational and deep Gaussian processes}
\label{sec:prelim:svgp-dgp}
Gaussian processes (GPs) define a nonparametric prior over functions, $h \sim \mathcal{GP}(0,\kappa)$, where $\kappa$ is a positive-definite covariance kernel. For inputs $\mathbf X=\{\vx_i\}_{i=1}^{N}$, the corresponding function values follow $\mathbf h \sim \mathcal N(\mathbf 0,\mK_{XX})$, with $[\mK_{XX}]_{ij}=\kappa(\vx_i,\vx_j)$. Exact GP inference requires $\mathcal O(N^3)$ time and $\mathcal O(N^2)$ memory, making it impractical for dense field observations.

Sparse variational GPs address this by introducing $M \ll N$ inducing variables $\va=h(\mathbf Z)$ at inducing locations $\mathbf Z$, reducing inference to a lower-dimensional variational problem. A Gaussian variational posterior $q(\va)=\mathcal N(\vm,\mathbf S)$ is optimized through the evidence lower bound
\begin{equation}
\mathcal L_{\mathrm{SVGP}}
=
\mathbb E_{q(\vf)}[\log p(\vy|\vf)]
-
\KL(q(\va)\|p(\va)),
\end{equation}
where $\vy$ are observations and $\vf=h(\mathbf X)$ are the latent function values at the inputs. The first term enforces data fidelity, while the KL term regularizes toward the GP prior.
For numerical stability, sparse GPs are commonly expressed in whitened coordinates. Writing $\va=\mL\vv$, with $\mL$ the Cholesky factor of $\mK_{ZZ}$ plus a small diagonal jitter, yields a standard Gaussian prior $p(\vv)=\mathcal N(\mathbf 0,\mI)$, which decouples the prior geometry from the kernel hyperparameters and places inference in a normalized latent space.

Deep Gaussian processes (DGPs) extend this framework by composing multiple GP mappings, $\vf_\ell=h_\ell(\vf_{\ell-1})$, yielding hierarchical non-Gaussian function priors capable of representing non-stationarity and multi-scale structure \citep{damianou2013deep}. Sparse variational inference introduces inducing variables at each layer, with posterior inference performed using doubly stochastic variational optimization \citep{salimbeni2017doubly}.
For field-valued prediction, latent probabilistic representations are often coupled with coordinate-based decoders of the form $u(\vx)=D_\theta(\vx;\veta)$, frequently implemented using Fourier-feature parameterizations \citep{rahimi2007random}. This separates uncertainty modeling in latent space from spatial reconstruction, enabling flexible function representation over arbitrary coordinates.

\subsection{Diffusion bridges and the Girsanov path-space KL}\label{sec:prelim:bridge}

Standard variational families restrict the approximate posterior to a parametric class, typically Gaussian, which is often too rigid.
Diffusion variational inference \citep{piriyakulkij2025ddvi,xu2025dbvi} replaces this by the terminal-time marginal $V_1$ of a stochastic differential equation on $[0,1]$ with a learned drift.
The reference is an Ornstein--Uhlenbeck (OU) process $\dif U_t = -r\,U_t\dif t + \sqrt{2r}\,\dif W_t$ with rate $r>0$, whose stationary distribution is the unit-Gaussian prior on whitened inducing variables.
Girsanov's theorem \citep{oksendal2003stochastic} expresses the path-space KL between the learned and reference measures as an expectation along simulated paths, which avoids any density evaluation of $V_1$ (\cref{sec:method:freeenergy}).
In \textsc{BRAID}, multi-modality across branches is carried by a discrete branch latent (\cref{sec:method}), and the bridge provides an expressive family for the non-Gaussian structure within each branch.

\section{Methodology}\label{sec:method}

In this section, we construct \textsc{BRAID} from three requirements imposed by \cref{sec:prelim:gibbs}. The variational posterior must be multi-modal, since the Gibbs target is a $K$-component mixture, expressive within each branch, and amortized across $\veta$. We meet them with a categorical branch latent, a diffusion-bridge family over whitened inducing variables, and a hypernetwork that conditions every variational parameter on $\veta$.

\subsection{Branch-aware generative model}\label{sec:method:model}

\textsc{BRAID} generates a solution field in three stages: a branch index selects the branch, a sparse latent GP over parameters and branches gives a continuous latent, and a decoder maps the GP value to the field.

The branch index $b\in\{1,\dots,K\}$ has the uniform prior $p(b)=\Cat(\bm{\pi}_0)$ with $\pi_{0,k}=1/K$. We do not let this prior depend on $\veta$, so that parameter-dependent branch probabilities are learned by the variational posterior $q_\psi(b\mid\veta)$ (\cref{sec:method:variational}) rather than encoded by a deterministic selector.

The latent GP $h:\R^{p+K}\to\R^{d_h}$ acts on the inputs $X=(\veta,b)$ through the separable kernel $\kappa\bigl((\veta,b),(\veta',b')\bigr) = \kappa_{\veta}(\veta,\veta')\,\kappa_b(b,b')$, where $\kappa_{\veta}$ is a Mat\'ern-$5/2$ kernel and $\kappa_b$ is a kernel over the one-hot branch indicator. As in \cref{sec:prelim:svgp-dgp}, we represent $h$ by its values $\va$ at $M$ inducing inputs $\mathbf Z$, written in whitened coordinates as $\va=(\mI_{d_h}\otimes\mL)\,\vv$ with $\vv\in\R^{Md_h}$ and $p(\vv)=\cN(\mathbf{0},\mI)$. Given $\va$, the GP value $h=h(X)$ follows the sparse conditional
\begin{equation*}
h\mid\va\sim\cN\bigl(\mK_{XZ}\mK_{ZZ}^{-1}\va,\;\kappa(X,X)-\mK_{XZ}\mK_{ZZ}^{-1}\mK_{ZX}\bigr),
\end{equation*}
applied independently to each of the $d_h$ output dimensions. The inducing inputs $\mathbf Z$ and the kernel hyperparameters are learned (\cref{app:details}).

A hypernetwork $\cH_\theta$ maps the GP value to the weights $\vw=\cH_\theta(\veta,b,h)+\mathbf{B}_b$ of a spectral decoder $D_\theta$, which outputs the field $u=D_\theta(\,\cdot\,;\vw)$. Here $\mathbf{B}_b$ is a learnable branch bias (\cref{fig:schematic}b). We write $u=g_\theta(\,\cdot\,;\veta,b,\vv)$ for the whole map, absorbing the draw from the GP conditional, so that the model factorizes as
\begin{equation}\label{eq:joint}
p(b,\vv,u\mid\veta) \;=\; p(b)\;p(\vv)\;\delta\!\bigl(u - g_\theta(\,\cdot\,;\veta,b,\vv)\bigr).
\end{equation}
The Dirac $\delta$ makes $u$ a deterministic function of the latents through the decoder, whose parameters $\theta$ are trained through the physics energy (\cref{sec:method:freeenergy}).
With this model, the Gibbs target~\eqref{eq:gibbs} lifts to the joint $(b,\vv,u)$ space,
\begin{equation}\label{eq:joint_target}
\pi_\beta(b,\vv,u\mid\veta) \;\propto\; p(b)\,p(\vv)\,\delta\!\bigl(u - g_\theta\bigr)\,e^{-E_\beta(u;\veta)}.
\end{equation}
The exponential factor is the physics potential, not a data likelihood, since there are no observations, only PDE constraints.
We approximate $\pi_\beta$ by a variational posterior $q$ that minimizes the reverse Kullback--Leibler divergence $\KL(q\,\|\,\pi_\beta)$.

\subsection{Variational family: branch posterior and diffusion bridge}\label{sec:method:variational}

The variational posterior replaces the priors $p(b)$ and $p(\vv)$ by learned, parameter-dependent factors,
\begin{equation}\label{eq:varfam}
q(b,\vv\mid\veta) \;=\; q_\psi(b\mid\veta)\,q_\phi(\vv\mid\veta,b),
\end{equation}
with the first factor capturing the discrete branch choice and the second capturing within-branch geometry.

\paragraph{Branch posterior.}
We set $q_\psi(b\mid\veta) = \Cat\bigl(\bm{\rho}_\psi(\veta)\bigr)$ with $\bm{\rho}_\psi(\veta) = \softmax\bigl(\mathrm{MLP}_\psi(\veta)\bigr)$.
During training, the expectation over $b$ is computed exactly as a $\bm{\rho}$-weighted sum over the $K$ components, and for large $K$ the Gumbel--Softmax relaxation \citep{jang2017categorical,maddison2017concrete} offers a sampled alternative. At evaluation, every component is sampled and weighted by $\rho_k$.

\paragraph{Diffusion-bridge posterior over inducing variables.}
Multi-modality across branches is carried by $b$, but within a branch the Gibbs target~\eqref{eq:joint_target} need not be Gaussian in $\vv$, in particular at moderate $\beta$. Following the diffusion-VI line of work \citep{piriyakulkij2025ddvi,xu2025dbvi}, we therefore parameterize $q_\phi(\vv\mid\veta,b)$ implicitly as the terminal-time marginal of a learned SDE, a richer family than a Gaussian,
\begin{equation}\label{eq:sde}
\begin{aligned}
\dif V_t &= \bigl[-r V_t + 2r\,s_\phi(V_t,t;\veta,b)\bigr]\dif t + \sqrt{2r}\,\dif W_t,\\
V_0 &\sim \cN\!\bigl(\vmu_\phi(\veta,b),\,\mSigma_\phi(\veta,b)\bigr),\qquad t\in[0,1].
\end{aligned}
\end{equation}
Here $s_\phi$ is a score network conditioned on $(\veta,b)$ through a feature-wise conditional bias \citep{perez2018film}, so each branch has its own drift, and $(\vmu_\phi,\mSigma_\phi)$ come from a small amortization MLP.
The reference process is the OU dynamics with $s_\phi\equiv 0$ and $V_0\sim\cN(\mathbf{0},\mI)$, whose stationary distribution is the prior $p(\vv)=\cN(\mathbf{0},\mI)$.
We integrate~\eqref{eq:sde} with the exponential time-differencing (ETD-1) scheme \citep{hochbruck2010exponential} with $N_{\mathrm{sde}}$ steps. On the forward benchmarks of \cref{sec:experiments}, where the target is close to Gaussian within each branch, a Gaussian $q_\phi$ per branch performs comparably (\cref{app:ablation}).

\subsection{Physics-informed variational free energy}\label{sec:method:freeenergy}

Minimizing $\KL(q\,\|\,\pi_\beta)$ leads to the variational free energy of \cref{prop:elbo}. We call it a free energy rather than an ELBO because the target is a Gibbs measure, not a posterior conditioned on observations.

\begin{restatable}[Physics free-energy decomposition]{proposition}{restateElbo}\label{prop:elbo}
For the generative model~\eqref{eq:joint} with target~\eqref{eq:joint_target} and the variational family~\eqref{eq:varfam}, $\KL(q\,\|\,\pi_\beta) = -\cL(\veta) + \log Z_\beta(\theta,\veta)$, where $Z_\beta(\theta,\veta)$ is the partition function of $\pi_\beta$ and
\begin{equation}\label{eq:elbo}
\begin{aligned}
\cL(\veta) \;=\; &\underbrace{-\E_q\!\bigl[E_\beta(u;\veta)\bigr]}_{\text{physics potential energy}}\\
&-\; \underbrace{\KL\!\bigl(q_\psi(b\mid\veta)\,\|\,p(b)\bigr)}_{\cJ_{\mathrm{br}}}\\
&-\; \underbrace{\E_{q_\psi(b)}\!\bigl[\KL\!\bigl(q_\phi(\vv\mid\veta,b)\,\|\,p(\vv)\bigr)\bigr]}_{\cJ_{\mathrm{ind}}}.
\end{aligned}
\end{equation}
\end{restatable}

\Cref{app:proof_elbo} gives the derivation. Since $\log Z_\beta(\theta,\veta)$ depends on the decoder but not on $q$, maximizing $\cL$ jointly in $q$ and $\theta$ is a variational EM procedure, as in variational autoencoders. The analysis of \cref{sec:theory} is therefore stated for a given decoder.
The branch term $\cJ_{\mathrm{br}}=\sum_k\rho_k(\log\rho_k - \log\pi_{0,k})$ is closed form, and Girsanov's theorem gives a tractable upper bound on the inducing-variable term $\cJ_{\mathrm{ind}}$, which is intractable for the diffusion-bridge family.

\begin{restatable}[Girsanov path-space bound]{proposition}{restateGirsanov}\label{prop:girsanov}
Let $Q_\phi$ and $P_{\mathrm{ref}}$ denote the path measures of the learned and reference SDEs on $C([0,1],\R^{Md_h})$, and assume that $s_\phi$ is uniformly bounded so that Novikov's condition holds.
Then $Q_\phi\ll P_{\mathrm{ref}}$ and
\begin{equation}\label{eq:pathkl}
\begin{aligned}
\KL\!\bigl(q_\phi(V_1\!\mid\!\veta,b)\,\|\,p(\vv)\bigr)
&\;\leq\; \KL(Q_\phi\,\|\,P_{\mathrm{ref}})\\
&\;=\; \cJ_{\mathrm{init}} + \cJ_{\mathrm{path}},
\end{aligned}
\end{equation}
where $\cJ_{\mathrm{init}} = \KL\!\bigl(\cN(\vmu_\phi,\mSigma_\phi)\,\|\,\cN(\mathbf{0},\mI)\bigr)$ is closed form, and $\cJ_{\mathrm{path}} = r\,\E_{Q_\phi}\!\int_0^1\norm{s_\phi(V_t,t;\veta,b)}^2\dif t$.
\end{restatable}

\Cref{app:proof_girsanov} gives the proof, and in training $\cJ_{\mathrm{path}}$ is estimated along the simulated trajectory.
Substituting~\eqref{eq:pathkl} into~\eqref{eq:elbo} yields the training objective
\begin{equation}\label{eq:loss}
\begin{aligned}
\cJ(\veta) \;=\; &\cJ_{\mathrm{phys}}(\veta) + w_{\mathrm{kl}}\bigl[\cJ_{\mathrm{br}} + \cJ_{\mathrm{init}} + \cJ_{\mathrm{path}}\bigr]\\
&-\; \lambda_{\mathrm{ent}}\,H\!\bigl(\bm{\rho}_\psi(\veta)\bigr),
\end{aligned}
\end{equation}
where $\cJ_{\mathrm{phys}} = \E_q\!\bigl[E_\beta(u;\veta)\bigr]$ is the expected physics energy, the KL weight $w_{\mathrm{kl}}$ is warmed up from $0$ to $1$, and the entropy weight $\lambda_{\mathrm{ent}}$ decays to a floor $\lambda_{\mathrm{floor}}>0$ and stays there (\cref{app:schedule}). With a uniform prior, the entropy reward in $\cJ_{\mathrm{br}}=\log K-H(\bm{\rho}_\psi)$ carries the weight $w_{\mathrm{kl}}$, which starts at zero, so the separate term keeps a positive entropy weight at every step, as \cref{prop:nocollapse} requires. A small $\ell^2$ penalty on the hypernetwork output is omitted from~\eqref{eq:loss}.
By the chain rule, the gap in~\eqref{eq:pathkl} equals $\E_{q_\phi(V_1)}\KL\bigl(Q_\phi(\,\cdot\mid V_1)\,\|\,P_{\mathrm{ref}}(\,\cdot\mid V_1)\bigr)$, so the bound is tight if and only if the learned process, conditioned on its endpoint, coincides with the reference bridge.

\paragraph{Training.}
We first pretrain the decoder on the physics at a nominal parameter value and give each component a distinct generic initial guess, such as a fixed amplitude or an analytic roll mode, as one would supply to Newton's method. Joint training then minimizes~\eqref{eq:loss} with $\veta$ drawn uniformly from the parameter range. All stages use only the physics residual and no reference solutions (\cref{app:schedule} and \cref{alg:train}).

\section{Theoretical Analysis}\label{sec:theory}

\begin{figure}[t]
\centering
\includegraphics[width=\textwidth]{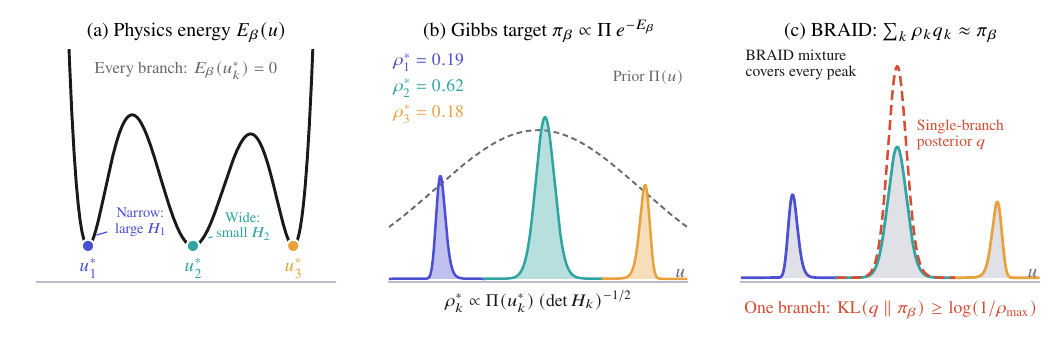}
\caption{%
\textbf{Illustration of the theory.}
(a)~Every branch is a zero of the physics energy, and a narrow basin has a large Hessian.
(b)~At low temperature, the Gibbs target is a mixture of branch-local Laplace components whose weights depend on the prior and on the curvature of each basin (\cref{prop:ident}).
(c)~A single-branch approximation incurs a reverse-KL gap (\cref{cor:klgap}), whereas the \textsc{BRAID} mixture covers every peak (\cref{thm:consistency}).}
\label{fig:theory}
\end{figure}

In this section, we analyze the Gibbs target and its variational approximation for a given decoder. \Cref{fig:theory} illustrates the three main results, and \cref{app:proofs} gives the proofs.

At low temperature, the Gibbs target concentrates around the zeros of the physics energy, and each zero receives a mass that decreases with the curvature of its basin.

\begin{restatable}[Branch identifiability under residual separation]{proposition}{restateIdent}\label{prop:ident}
Let $\{u_k^{*}\}_{k=1}^K$ be isolated nondegenerate solutions of $\mathcal{R}[u;\veta]\!=\!0$, $\mathcal{B}[u;\veta]\!=\!0$ inside the finite-dimensional decoder image, and let $\{\mathcal{U}_k\}_{k=1}^K$ be disjoint neighborhoods of these solutions. For a fixed ratio $\gamma/\beta$, define the residual separation outside these neighborhoods as
\begin{equation}\label{eq:rsep}
\delta(\veta) \;=\; \inf_{u\notin\cup_{k=1}^K\mathcal{U}_k}\Bigl(\norm{\mathcal{R}[u;\veta]}_{L^2(\Omega)}^2+\tfrac{\gamma}{\beta}\norm{\mathcal{B}[u;\veta]}_{L^2(\partial\Omega)}^2\Bigr)^{1/2}.
\end{equation}
If $\delta(\veta)>0$ and $\Pi(u_k^{*})>0$ for every $k$, then as $\beta\to\infty$ the Gibbs target~\eqref{eq:gibbs} admits a $K$-component branch-local Laplace decomposition. The component weights converge to
\[
\rho_k^{*}
=
\frac{\Pi(u_k^{*})(\det \mathbf{H}_k)^{-1/2}}
{\sum_j \Pi(u_j^{*})(\det \mathbf{H}_j)^{-1/2}},
\quad
\mathbf{H}_k=\nabla^2 E_\beta|_{u_k^{*}}.
\]
\end{restatable}

This result motivates the discrete branch latent $b$, and \cref{cor:klgap} quantifies the reverse-KL gap of any single-branch variational family (proof in \cref{app:proof_ident}). The isolated-solutions condition fails at folds, where $\delta(\veta)\to0$, and at parameter values where new branches appear. Continuous symmetries, such as translations of convection rolls, also violate it, so we score such patterns up to translations and reflections.

The entropy term rewards spreading mass over the components, while components that share the decoder can differ only by a bounded amount in physics energy.

\begin{restatable}[No-collapse guarantee]{proposition}{restateNoCollapse}\label{prop:nocollapse}
Let the learnable branch-bias matrix $\mB\in\R^{K\times\Dtotal}$ have diameter $D_{\mB}=\max_{k\neq k'}\norm{\mathbf{B}_k - \mathbf{B}_{k'}}_2$, and assume (i) $\pi_{0,k}>0$ for all $k$, (ii) $\lambda_{\mathrm{ent}}\geq\lambda_{\mathrm{floor}}>0$, and (iii) $E_\beta$ is $L_\mathcal{R}$-Lipschitz in the decoder weights.
Then at every stationary point of~\eqref{eq:loss} the branch posterior satisfies
\begin{equation}\label{eq:nocollapse}
\min_k \rho_k(\veta) \;>\; 0.
\end{equation}
For a uniform branch prior, this gives the explicit bound
$\min_k \rho_k(\veta) \geq K^{-1}\exp\bigl(-L_\mathcal{R}D_{\mB}/\lambda_{\mathrm{floor}}-\bar\cJ_{\mathrm{ind}}\bigr)$, where $\bar\cJ_{\mathrm{ind}}=\max_k\bigl(\cJ_{\mathrm{init}}^{(k)}+\cJ_{\mathrm{path}}^{(k)}\bigr)$.
\end{restatable}

This turns the entropy floor and the symmetry-breaking branch bias into a quantitative guarantee against branch collapse (\cref{app:proof_nocollapse}). Since the entropy weight stays at $\lambda_{\mathrm{floor}}$, the stationarity conditions give tempered stationary weights
\begin{equation*}
\rho_k \;\propto\; \pi_{0,k}^{\,w_{\mathrm{kl}}/(w_{\mathrm{kl}}+\lambda_{\mathrm{floor}})}\exp\!\Bigl(-\frac{\cJ^{(k)}}{w_{\mathrm{kl}}+\lambda_{\mathrm{floor}}}\Bigr),
\end{equation*}
where $\cJ^{(k)}$ is the expected physics energy of component $k$ plus its weighted bridge KL bound $w_{\mathrm{kl}}(\cJ_{\mathrm{init}}^{(k)}+\cJ_{\mathrm{path}}^{(k)})$. With a uniform prior, the learned weights are therefore uniform whenever every branch is solved equally well.

\Cref{prop:nocollapse} bounds the mass of every component. Their distinctness comes from distinct initial guesses, from the energy barriers between branches, which reverse-KL minimization does not cross, and from the geometry of the branch biases (\cref{cor:deflation}).

If each branch-local Laplace component can be represented by one mixture component, the best variational approximation inherits the Laplace limit.

\begin{restatable}[Posterior consistency as $\beta\to\infty$]{theorem}{restateConsistency}\label{thm:consistency}
Let the assumptions of \cref{prop:ident} hold, let the variational family contain at least $K$ branches with a bridge family that expresses each within-branch Laplace component up to TV error $\varepsilon_\phi$, and let $\hat q_\beta$, with branch weights $\hat\rho_{\beta,k}$, denote any global minimizer of $\KL(q\,\|\,\pi_\beta)$ over the variational family of \cref{sec:method:variational}.
Then there exists $\beta_0>0$ such that for all $\beta\geq\beta_0$,
\begin{equation}\label{eq:consistency}
\begin{gathered}
\TV\!\bigl(\hat q_\beta,\,\pi_\beta\bigr) \;\leq\; C_1\,\beta^{-1/2} + \omega(\varepsilon_\phi),\\
\limsup_{\beta\to\infty}|\hat\rho_{\beta,k}-\rho_k^{*}| \;\leq\; 2\,\omega(\varepsilon_\phi),
\end{gathered}
\end{equation}
where $\rho_k^{*}$ are the limiting weights of \cref{prop:ident} and $\omega$ is a function with $\omega(\varepsilon)\to0$ as $\varepsilon\to0$ that depends only on $\delta(\veta)$, $\{\beta^{-1}\mathbf{H}_k\}$, and $K$.
In particular, $\hat\rho_{\beta,k}\to\rho_k^{*}$ in the joint limit $\beta\to\infty$ and $\varepsilon_\phi\to0$.
\end{restatable}

\Cref{thm:consistency} establishes consistency in the well-specified regime, up to the approximation error of the bridge family, and \cref{app:proof_consistency} gives the proof with an explicit form of $\omega$. Training minimizes the path-space bound~\eqref{eq:pathkl} rather than the marginal KL, and the following corollary accounts for the gap.

\begin{restatable}[Effect of the bridge gap]{corollary}{restateGap}\label{cor:gap}
Let the assumptions of \cref{thm:consistency} hold, and let the gap in~\eqref{eq:pathkl} be at most $\Delta_\phi$ for every member of the variational family. Then any global minimizer $\tilde q_\beta$ of $-\cL$, with $\cJ_{\mathrm{ind}}$ replaced by its path-space bound, satisfies the bound on $\TV$ in~\eqref{eq:consistency} with $(\Delta_\phi/2)^{1/2}$ added to its right-hand side.
\end{restatable}

The proof follows from the chain rule for KL and Pinsker's inequality (\cref{app:proof_consistency}).
For $K=1$, the free energy~\eqref{eq:elbo} recovers sparse VFE \citep{titsias2009variational} plus the physics energy (\cref{lem:vfe}). These results, together with the amortization bound of \cref{prop:amort}, apply on the training range of $\veta$, and predictions outside it are extrapolations.

\section{Experiments}\label{sec:experiments}

In this section, we evaluate \textsc{BRAID} on five benchmarks with coexisting solution branches. \Cref{sec:exp:setup} describes the setup, \cref{sec:exp:recovery} reports branch recovery and accuracy, and \cref{sec:exp:uq} examines the predictive uncertainty and the ablations.

\subsection{Setup}\label{sec:exp:setup}

\paragraph{Benchmarks.}
\Cref{tab:benchmarks} lists the five systems, which span one to three spatial dimensions and several bifurcation mechanisms. For each system, a single \textsc{BRAID} model is trained over the stated parameter range and evaluated on a grid inside it. Reference solutions enter only the evaluation, and for Rayleigh--B\'enard convection they are steady states computed with Dedalus \citep{burns2020dedalus}, whose heat transport matches published values \citep{wen2022steady}. All runs use Adam \citep{kingma2014adam}, and \cref{app:details} gives the per-system settings and the PDE definitions. We report five seeds per system and three for convection.

\begin{table}[t]
\caption{Benchmark PDEs. $K$ is the number of target branches. For Allen--Cahn, the target is the mirror pair $\pm u_1$ among several exact solutions (\cref{app:details}).}
\label{tab:benchmarks}\centering\small
\begin{tabular}{@{}lccl@{}}
\toprule
PDE & $K$ & Trained over & Key difficulty\\
\midrule
Bratu 1D & 2 & $\lambda\in[1.5,3.0]$ & fold at $\lambda_c\approx3.51$\\
Allen--Cahn 1D & 2 & $\varepsilon\in[0.005,0.02]$ & trivial solution $u=0$ attracts gradient descent\\
Bratu 2D & 2 & $\lambda\in[3.0,6.5]$ & fold at $\lambda_c\approx6.81$, large amplitude ratio\\
Rayleigh--B\'enard 2D & 3 & $\Ra\in[4500,5500]$ & conduction is an exact solution\\
Rayleigh--B\'enard 3D & 3 & $\Ra\in[4500,5500]$ & rolls along $x$ and $y$, and square cells\\
\bottomrule
\end{tabular}
\end{table}

\paragraph{Baselines.}
To our knowledge, no prior method targets the data-free discovery of coexisting branches with uncertainty, so we compare with the strongest physics-informed solvers in each class. These are a 20-seed PINN ensemble \citep{raissi2019physics}, three uncertainty-aware PINNs (MC-Dropout, a deep ensemble \citep{lakshminarayanan2017simple}, and a Laplace-PINN \citep{graczyk2024bayesian}), a physics-informed Fourier neural operator (PI-FNO) \citep{li2021fourier}, and deflation \citep{farrell2015deflation,gu2021deflation_nn}. All methods are trained on the governing equations and boundary conditions alone. The baselines are trained separately at each parameter value, whereas \textsc{BRAID} trains one model per system (\cref{app:baselines}). Physics-informed conditional diffusion \citep{garg2026pdediff} learns from solution samples together with physics losses, so it falls outside the data-free setting.

\paragraph{Metrics.}
The predictive variance of a mixture adds the spread between branch means to the spread within each branch (\cref{lem:calibration}), so pooled scores are misleading when several solutions coexist, and we score every target branch separately. Each prediction is assigned to its nearest reference branch, and a branch counts as recovered if the relative $L^2$ error of the assigned prediction is below $0.9$, which excludes the trivial solution. We report the relative $L^2$ error of the mean and the CRPS of the predictive samples, computed for every method with the same functions. Coverage and NLL use one temperature fitted on held-out parameter values (\cref{app:protocol}).

\subsection{Branch recovery and accuracy}\label{sec:exp:recovery}

\begin{table*}[t]
\centering
\caption{Results per target branch: (a)~relative $L^2$ error of the mean and (b)~CRPS of the predictive samples, as the mean over runs with the standard deviation below. ---: not recovered; $\circ$: converged to the trivial state ($u=0$ or conduction). Deflation is deterministic and has no CRPS, and on convection its stages start from reference fields. Bold: best; underline: second best.}
\label{tab:branches}
\footnotesize
\setlength{\tabcolsep}{2.1pt}
\begin{tabular}{@{}lcccccccccccc@{}}
\toprule
 & \multicolumn{2}{c}{Bratu 1D} & \multicolumn{2}{c}{Allen--Cahn} & \multicolumn{2}{c}{Bratu 2D} & \multicolumn{3}{c}{RB 2D} & \multicolumn{3}{c}{RB 3D} \\
\cmidrule(lr){2-3} \cmidrule(lr){4-5} \cmidrule(lr){6-7} \cmidrule(lr){8-10} \cmidrule(lr){11-13}
Method & lower & upper & $-u_1$ & $+u_1$ & lower & upper & 1 & 2 & 3 & $x$ & $y$ & sq. \\
\midrule
\multicolumn{13}{@{}l}{\emph{(a) Relative $L^2$ error $\downarrow$}} \\
\addlinespace[1pt]
PINN ensemble & \ms{$\bm{4.0\mathrm{e}{-5}}$}{$\pm 0.7\mathrm{e}{-5}$} & --- & $\circ$ & $\circ$ & \ms{$\bm{5.7\mathrm{e}{-3}}$}{$\pm 0.4\mathrm{e}{-3}$} & --- & $\circ$ & $\circ$ & $\circ$ & $\circ$ & $\circ$ & $\circ$ \\
MC-Dropout & \ms{$0.15$}{$\pm 0.05$} & --- & $\circ$ & $\circ$ & \ms{$0.19$}{$\pm 0.05$} & --- & $\circ$ & $\circ$ & $\circ$ & $\circ$ & $\circ$ & $\circ$ \\
Deep ensemble & \ms{\underline{$5.3\mathrm{e}{-5}$}}{$\pm 2.9\mathrm{e}{-5}$} & --- & $\circ$ & $\circ$ & \ms{$0.073$}{$\pm 0.062$} & --- & $\circ$ & $\circ$ & $\circ$ & $\circ$ & $\circ$ & $\circ$ \\
Laplace-PINN & \ms{$0.035$}{$\pm 0.015$} & --- & $\circ$ & $\circ$ & \ms{$0.075$}{$\pm 0.043$} & --- & $\circ$ & $\circ$ & $\circ$ & $\circ$ & $\circ$ & $\circ$ \\
PI-FNO & \ms{$0.012$}{$\pm 0.005$} & --- & $\circ$ & $\circ$ & \ms{$0.067$}{$\pm 0.009$} & --- & $\circ$ & $\circ$ & $\circ$ & $\circ$ & $\circ$ & $\circ$ \\
Deflation & \ms{$6.2\mathrm{e}{-5}$}{$\pm 6.8\mathrm{e}{-5}$} & \ms{\underline{$3.8\mathrm{e}{-3}$}}{$\pm 4.4\mathrm{e}{-3}$} & \ms{\underline{$0.23$}}{$\pm 0.03$} & \ms{\underline{$0.21$}}{$\pm 0.03$} & \ms{\underline{$6.7\mathrm{e}{-3}$}}{$\pm 0.9\mathrm{e}{-3}$} & \ms{\underline{$0.13$}}{$\pm 0.16$} & \ms{\underline{$0.24$}}{$\pm 0.04$} & \ms{\underline{$0.21$}}{$\pm 0.03$} & \ms{\underline{$0.27$}}{$\pm 0.01$} & --- & --- & --- \\
\midrule
\textsc{BRAID} (ours) & \ms{$2.6\mathrm{e}{-3}$}{$\pm 0.5\mathrm{e}{-3}$} & \ms{$\bm{4.9\mathrm{e}{-4}}$}{$\pm 4.0\mathrm{e}{-4}$} & \ms{$\bm{0.014}$}{$\pm 0.001$} & \ms{$\bm{0.013}$}{$\pm 0.001$} & \ms{$0.014$}{$\pm 0.003$} & \ms{$\bm{5.3\mathrm{e}{-3}}$}{$\pm 0.9\mathrm{e}{-3}$} & \ms{$\bm{1.0\mathrm{e}{-3}}$}{$\pm 2\mathrm{e}{-5}$} & \ms{$\bm{3.6\mathrm{e}{-4}}$}{$\pm 0.1\mathrm{e}{-4}$} & \ms{$\bm{9.2\mathrm{e}{-4}}$}{$\pm 0.1\mathrm{e}{-4}$} & \ms{$\bm{0.011}$}{$\pm 1\mathrm{e}{-5}$} & \ms{$\bm{0.011}$}{$\pm 1\mathrm{e}{-5}$} & \ms{$\bm{0.027}$}{$\pm 2\mathrm{e}{-6}$} \\
\midrule
\multicolumn{13}{@{}l}{\emph{(b) CRPS $\downarrow$}} \\
\addlinespace[1pt]
PINN ensemble & \ms{$\bm{5.5\mathrm{e}{-6}}$}{$\pm 2.7\mathrm{e}{-6}$} & --- & $\circ$ & $\circ$ & $\bm{1.5\mathrm{e}{-3}}$ & --- & $\circ$ & $\circ$ & $\circ$ & $\circ$ & $\circ$ & $\circ$ \\
MC-Dropout & \ms{$0.026$}{$\pm 0.013$} & --- & $\circ$ & $\circ$ & \ms{$0.033$}{$\pm 0.016$} & --- & $\circ$ & $\circ$ & $\circ$ & $\circ$ & $\circ$ & $\circ$ \\
Deep ensemble & \ms{\underline{$6.7\mathrm{e}{-6}$}}{$\pm 4.1\mathrm{e}{-6}$} & --- & $\circ$ & $\circ$ & \ms{$0.017$}{$\pm 0.016$} & --- & $\circ$ & $\circ$ & $\circ$ & $\circ$ & $\circ$ & $\circ$ \\
Laplace-PINN & \ms{$0.024$}{$\pm 4\mathrm{e}{-4}$} & --- & $\circ$ & $\circ$ & \ms{$0.021$}{$\pm 0.003$} & --- & $\circ$ & $\circ$ & $\circ$ & $\circ$ & $\circ$ & $\circ$ \\
PI-FNO & \ms{$3.3\mathrm{e}{-3}$}{$\pm 2.4\mathrm{e}{-3}$} & --- & $\circ$ & $\circ$ & \ms{$0.019$}{$\pm 0.009$} & --- & $\circ$ & $\circ$ & $\circ$ & $\circ$ & $\circ$ & $\circ$ \\
\midrule
\textsc{BRAID} (ours) & \ms{$8.7\mathrm{e}{-4}$}{$\pm 1.9\mathrm{e}{-4}$} & \ms{$\bm{6.9\mathrm{e}{-4}}$}{$\pm 6.2\mathrm{e}{-4}$} & \ms{$\bm{8.1\mathrm{e}{-3}}$}{$\pm 0.7\mathrm{e}{-3}$} & \ms{$\bm{7.8\mathrm{e}{-3}}$}{$\pm 1.0\mathrm{e}{-3}$} & \ms{\underline{$5.3\mathrm{e}{-3}$}}{$\pm 1.1\mathrm{e}{-3}$} & \ms{$\bm{4.2\mathrm{e}{-3}}$}{$\pm 0.5\mathrm{e}{-3}$} & \ms{$\bm{2.9\mathrm{e}{-3}}$}{$\pm 0.1\mathrm{e}{-3}$} & \ms{$\bm{1.4\mathrm{e}{-3}}$}{$\pm 2\mathrm{e}{-5}$} & \ms{$\bm{3.3\mathrm{e}{-3}}$}{$\pm 0.1\mathrm{e}{-3}$} & \ms{$\bm{0.038}$}{$\pm 5\mathrm{e}{-5}$} & \ms{$\bm{0.038}$}{$\pm 8\mathrm{e}{-5}$} & \ms{$\bm{0.088}$}{$\pm 2\mathrm{e}{-5}$} \\
\bottomrule
\end{tabular}
\end{table*}

\Cref{tab:branches} lists every target branch separately. Single-solution methods recover at most the lower Bratu branch in each system, and on Allen--Cahn and convection they converge to the trivial state, which solves the equations but is not a target. Deflation recovers more branches, but on convection only when each stage starts from a reference field, and it misses all three 3D patterns even then. \textsc{BRAID} recovers all twelve target branches in every seed with balanced branch weights, and its effective number of components $K_{\mathrm{eff}}$, which merges components whose means differ by less than 10\%, equals $K$ in every run (\cref{tab:seeds}). On the single branch that they find, PINN-type methods reach a lower error than the network output of \textsc{BRAID}, which trades some point accuracy on easy branches for recovering every target branch with one amortized model. A standard Newton refinement of the \textsc{BRAID} means removes this gap (\cref{app:refinement}).

\begin{figure}[tbp]
\centering
\includegraphics[width=\textwidth]{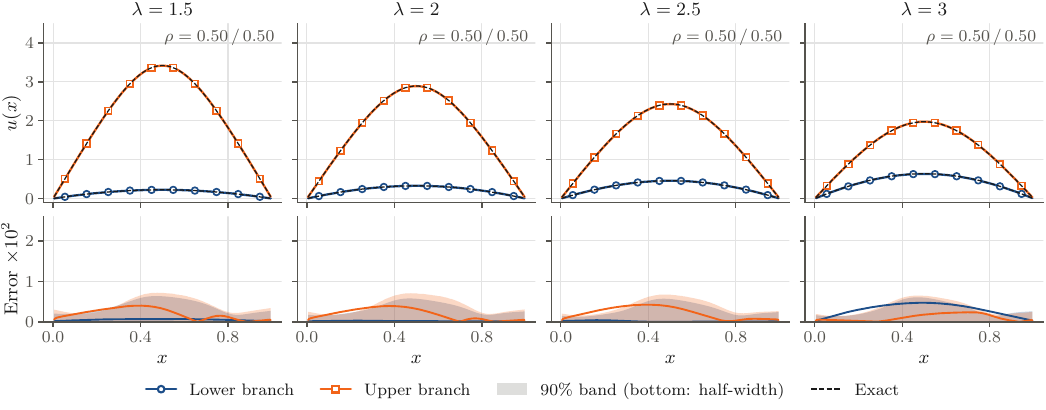}
\caption{%
\textbf{Bratu 1D: both branches from one model} (seed 0). Top: branch means with 90\% bands against the exact solutions (dashed) and the branch weights $\rho$. Bottom: error of each mean against the half-width of its band.}
\label{fig:bratu1d}
\end{figure}

\begin{figure}[tbp]
\centering
\includegraphics[width=\textwidth]{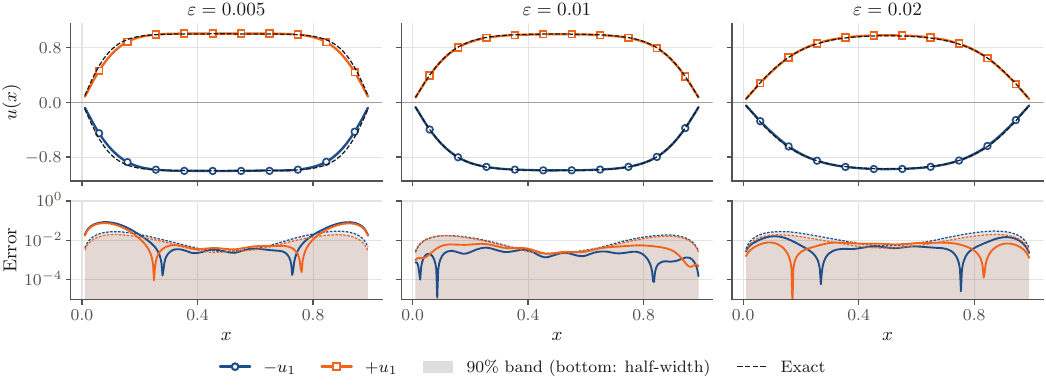}
\caption{%
\textbf{Allen--Cahn: the mirror pair $\pm u_1$ from one model.} Top: means with 90\% bands against the exact solutions. Bottom (log scale): error of each mean against the half-width of its band.}
\label{fig:allencahn}
\end{figure}

\paragraph{Per benchmark.}
On Bratu 1D, every PINN-type seed converges to the lower branch, while \textsc{BRAID} tracks both branches across the parameter range (\cref{fig:bratu1d}). On Allen--Cahn, every single-solution baseline converges to $u=0$, whereas \textsc{BRAID} recovers the mirror pair $\pm u_1$ with equal weights, as the symmetry of the problem requires (\cref{fig:allencahn}). On Bratu 2D, both branches are recovered in every seed across the range. On Rayleigh--B\'enard convection, the PINN-type baselines and PI-FNO converge to conduction, while \textsc{BRAID} recovers all three states in 2D and in 3D (\cref{fig:rb2d,fig:rb3d}). \Cref{fig:atlas} in the appendix shows every target branch of every system against the parameter, together with the baselines.

\begin{figure}[tbp]
\centering
\includegraphics[width=\textwidth]{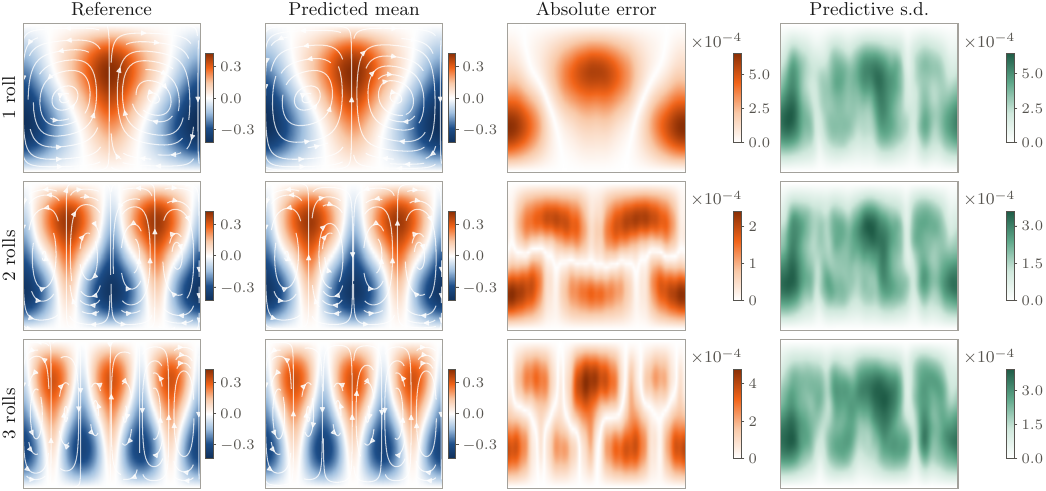}
\caption{%
\textbf{Rayleigh--B\'enard 2D at $\Ra=5000$.} The three roll states from one model, aligned up to translations and reflections. Columns: Dedalus reference, predicted mean, absolute error, and predictive standard deviation of the temperature, with streamlines.}
\label{fig:rb2d}
\end{figure}

\begin{figure}[tbp]
\centering
\includegraphics[width=0.9\textwidth]{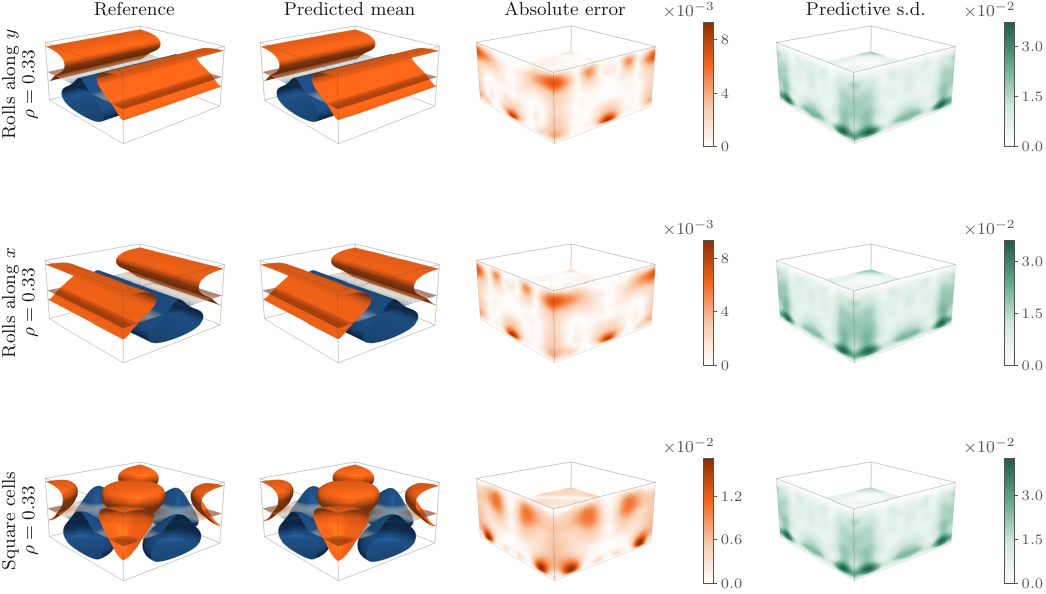}
\caption{%
\textbf{Rayleigh--B\'enard 3D at $\Ra=5000$.} Rolls along $y$, rolls along $x$, and square cells from one model against Dedalus references, with the same columns as \cref{fig:rb2d}.}
\label{fig:rb3d}
\end{figure}

\subsection{Uncertainty and ablations}\label{sec:exp:uq}

We calibrate the predictive spread of \textsc{BRAID} with one temperature fitted on held-out parameter values (\cref{app:protocol}), and \cref{tab:uq} reports the resulting coverage and NLL for every system. On the branch that every method recovers, the single-solution ensembles, which spend their whole capacity on one solution, are sharper and better calibrated (\cref{tab:calib-common}), but they give no uncertainty for the other branches, whereas \textsc{BRAID} quantifies it on every branch with one model. The amortized model also generalizes within the parameter range, and on convection its error stays small at Rayleigh numbers that were never solved during training (\cref{tab:across-ra}).

\paragraph{Ablations.} Each ingredient of \textsc{BRAID} is needed. With a single component (\textsc{BRAID}-1), identical initial guesses, or a branch bias that does not depend on the parameter, the upper Bratu branch is lost, whereas surplus components and the inverse temperature $\beta$ have little effect (\cref{app:ablation}).

\section{Related Work}\label{sec:related}

\paragraph{GP-based PDE solvers.}
Kernel and GP methods for PDEs include the physics-informed GP framework of \citet{raissi2017machine}, the GP collocation method of \citet{chen2021gphm} for nonlinear PDEs, and kernel methods for operator learning \citep{batlle2024physsgp}.
These inherit the favorable uncertainty properties of GPs but assume a single solution mode and scale cubically with the number of points.

\paragraph{PINNs and Bayesian extensions.}
Since their introduction \citep{raissi2019physics}, PINNs have been extended with NTK-based loss balancing \citep{wang2022ntk}, causal training \citep{wang2024causal}, Bayesian formulations via HMC or VI \citep{yang2021bpinns}, and Laplace approximations \citep{graczyk2024bayesian}.
None of these extensions addresses multi-modality, and the Laplace approximation is unimodal by construction. Bayesian PINNs can also be poorly calibrated \citep{psaros2023uncertainty}.

\paragraph{Neural operators.}
Fourier neural operators \citep{li2021fourier}, DeepONets \citep{lu2021deeponet}, and their many variants \citep{kovachki2023neural} learn parameter-to-solution maps and can be ensembled \citep{lakshminarayanan2017simple}, but each ensemble member is single-valued. LUNO \citep{magnani2025luno} linearizes a trained neural operator into a function-valued GP, and \citet{song2026structure} perturb the lifting module of a trained operator to estimate epistemic uncertainty. Both give unimodal uncertainty for surrogates learned from solution data. NINO \citep{hao2024nino} learns Newton's update as a neural operator from solver-computed Newton steps together with a physics-informed loss and computes several solutions, but it provides neither branch probabilities nor uncertainty. \textsc{BRAID} addresses the data-free setting and is complementary to operator surrogates when solution data are available.

\paragraph{Multi-modal discovery.}
Deflation \citep{farrell2015deflation} remains the dominant classical method for finding multiple PDE solutions, and recent work has adapted it to neural solvers \citep{gu2021deflation_nn}.
These methods discover branches sequentially, require a separate run per parameter value, and provide no uncertainty.
Physics-informed conditional diffusion \citep{garg2026pdediff} also targets multi-modal PDEs, but it learns from solution samples. The branch latent in \textsc{BRAID} provides amortized discovery with per-branch uncertainty, and the orthogonal branch-bias geometry recovers soft deflation as a special case (\cref{cor:deflation}).

\paragraph{Diffusion variational inference.}
DDVI \citep{sparse_GP_DDVI} and DBVI \citep{xu2025dbvi} introduced the path-space variational family for deep GP regression, which requires observations.
\textsc{BRAID} instead targets the Gibbs measure of the PDE residual, adds a discrete branch latent, amortizes over PDE parameters through a hypernetwork-driven spectral decoder, and links the variational minimizer to the exact $K$-component Gibbs target (\cref{thm:consistency}).
Within \textsc{BRAID}, the diffusion bridge is one of four components, and \textsc{BRAID}-1 with $K=1$ is the physics-only analogue of DDVI and DBVI.

\section{Conclusion}\label{sec:conclusion}
We have presented \textsc{BRAID}, a branch-aware variational framework that discovers coexisting solutions of parameter-indexed nonlinear PDEs in a single amortized model and equips each branch with a predictive distribution, without requiring labeled solution data.
By targeting the Gibbs measure induced by the PDE residual rather than a likelihood, and by coupling a categorical branch latent with a diffusion-bridge posterior over whitened latent GP inducing variables, \textsc{BRAID} turns multi-modal discovery into a structured variational inference problem.
Our identifiability, no-collapse, and consistency results characterize the target that \textsc{BRAID} approximates, and our experiments show that a single model recovers every target branch where PINN ensembles collapse.

\paragraph{Limitations.}
The current formulation targets parameter-indexed problems with a moderate, user-specified number of branches, and, like Newton's method and deflation, it needs distinct initial guesses for its components. The raw spread of the network is too narrow, so we report its uncertainty with a temperature fitted on held-out parameter values. Time-dependent bifurcations, regimes where branches appear or disappear, and problems with many or unknown branches are left for future work, and \cref{app:limitations} discusses these points in more detail.

\section*{Acknowledgments}
SK acknowledges the support received from the Ministry of Education (MoE) in the form of a Research Fellowship. SC acknowledges the financial support received from Anusandhan National Research Foundation (ANRF) via grant no. CRG/2023/007667. 

\section*{Code Availability}
The code is available at \url{https://github.com/csccm-iitd/BRAID_PDE}.


\clearpage
\appendix
\crefalias{section}{appendix}
\crefalias{subsection}{subappendix}

\setcounter{figure}{0}
\setcounter{table}{0}
\setcounter{equation}{0}
\setcounter{algorithm}{0}
\renewcommand{\thefigure}{A\arabic{figure}}
\renewcommand{\thetable}{A\arabic{table}}
\renewcommand{\theequation}{A\arabic{equation}}
\renewcommand{\thealgorithm}{A\arabic{algorithm}}
\renewcommand{\theHfigure}{appendix.figure.\arabic{figure}}
\renewcommand{\theHtable}{appendix.table.\arabic{table}}
\renewcommand{\theHequation}{appendix.equation.\arabic{equation}}
\providecommand{\theHalgorithm}{}
\renewcommand{\theHalgorithm}{appendix.algorithm.\arabic{algorithm}}

\etocdepthtag.toc{mtappendix}
\etocsettagdepth{mtmain}{none}
\etocsettagdepth{mtappendix}{subsection}
\renewcommand{\contentsname}{Appendix Contents}
\tableofcontents
\clearpage

\section{Proofs of Main Results}\label{app:proofs}

In this appendix, we prove the results stated in \cref{sec:method,sec:theory} and give supporting results. Throughout, $E_\beta(u;\veta) = \tfrac{\beta}{2}\norm{\mathcal{R}[u;\veta]}_{L^2(\Omega)}^2 + \tfrac{\gamma}{2}\norm{\mathcal{B}[u;\veta]}_{L^2(\partial\Omega)}^2$ is the physics energy, and all KL divergences are taken with respect to a common dominating measure.

\subsection{Proof of the free-energy decomposition}\label{app:proof_elbo}

\restateElbo*

\begin{proof}
The decoder $u=g_\theta(\,\cdot\,;\veta,b,\vv)$ is deterministic, so the target~\eqref{eq:joint_target} reduces to a density over $(b,\vv)$,
\begin{equation*}
\pi_\beta(b,\vv\mid\veta) \;=\; \frac{p(b)\,p(\vv)\,\exp\bigl(-E_\beta(g_\theta;\veta)\bigr)}{Z_\beta(\theta,\veta)},
\qquad
Z_\beta(\theta,\veta) \;=\; \sum_{b}\int p(b)\,p(\vv)\,\exp\bigl(-E_\beta(g_\theta;\veta)\bigr)\dif\vv,
\end{equation*}
with $p(b)=\Cat(b;\bm{\pi}_0)$ and $p(\vv)=\cN(\mathbf{0},\mI)$. Substituting $\log\pi_\beta = -E_\beta + \log p(b) + \log p(\vv) - \log Z_\beta$ into the reverse KL and using the factorization~\eqref{eq:varfam} gives
\begin{align*}
\KL(q\,\|\,\pi_\beta)
&= \E_q\bigl[\log q(b,\vv\mid\veta) - \log\pi_\beta(b,\vv\mid\veta)\bigr] \\
&= \E_q\bigl[E_\beta(u;\veta)\bigr] + \KL\bigl(q_\psi\,\|\,p(b)\bigr) + \E_{q_\psi}\bigl[\KL\bigl(q_\phi\,\|\,p(\vv)\bigr)\bigr] + \log Z_\beta(\theta,\veta).
\end{align*}
The first three terms are $-\cL(\veta)$.
\end{proof}

\subsection{Proof of the Girsanov path-space bound}\label{app:proof_girsanov}

\restateGirsanov*

Throughout, $Q_\phi$ is the path measure of the learned SDE~\eqref{eq:sde}, and $P_{\mathrm{ref}}$ is that of the reference Ornstein--Uhlenbeck process
\begin{equation*}
\dif U_t = -r\,U_t\,\dif t + \sqrt{2r}\,\dif W_t,\qquad U_0\sim\cN(\mathbf{0},\mI).
\end{equation*}
We write $q_0=\cN(\vmu_\phi,\mSigma_\phi)$ and $p_0=\cN(\mathbf{0},\mI)$ for the two initial laws.

\begin{proof}
\textit{Step 1: Absolute continuity.}
The two SDEs share the diffusion coefficient $\sqrt{2r}$, and their drifts differ by $2r\,s_\phi$, so the Girsanov integrand is $\alpha_t = \sqrt{2r}\,s_\phi(V_t,t)$. Since $\norm{s_\phi}\leq S$ by assumption,
\begin{equation*}
\E_{P_{\mathrm{ref}}}\Bigl[\exp\Bigl(\tfrac{1}{2}\int_0^1\norm{\alpha_t}^2\dif t\Bigr)\Bigr] \;\leq\; \exp(rS^2) \;<\; \infty,
\end{equation*}
and Novikov's condition holds. The initial laws are mutually absolutely continuous because $\mSigma_\phi\succ 0$, hence $Q_\phi\ll P_{\mathrm{ref}}$.

\textit{Step 2: Radon--Nikodym derivative.}
By Girsanov's theorem \citep{oksendal2003stochastic}, almost surely under $P_{\mathrm{ref}}$,
\begin{equation}\label{eq:app_rn}
\frac{\dif Q_\phi}{\dif P_{\mathrm{ref}}}(V) \;=\; \frac{q_0(V_0)}{p_0(V_0)}\exp\Bigl(\int_0^1 \sqrt{2r}\,s_\phi(V_t,t)^\top\dif W_t - r\int_0^1\norm{s_\phi(V_t,t)}^2\dif t\Bigr).
\end{equation}

\textit{Step 3: Path-space KL.}
Taking the expectation of the logarithm of~\eqref{eq:app_rn} under $Q_\phi$ gives
\begin{equation}\label{eq:app_kl_pre}
\KL(Q_\phi\,\|\,P_{\mathrm{ref}}) \;=\; \KL(q_0\,\|\,p_0) + \E_{Q_\phi}\Bigl[\int_0^1 \sqrt{2r}\,s_\phi^\top\dif W_t\Bigr] - r\,\E_{Q_\phi}\Bigl[\int_0^1\norm{s_\phi}^2\dif t\Bigr].
\end{equation}
Under $Q_\phi$, the process $\widetilde W_t = W_t - \int_0^t \alpha_\tau\,\dif\tau$ is a Brownian motion. Writing $\dif W_t = \dif\widetilde W_t + \alpha_t\,\dif t$ and using that the It\^o integral against $\widetilde W$ has zero mean,
\begin{equation*}
\E_{Q_\phi}\Bigl[\int_0^1 \sqrt{2r}\,s_\phi^\top\dif W_t\Bigr] \;=\; 2r\,\E_{Q_\phi}\Bigl[\int_0^1\norm{s_\phi}^2\dif t\Bigr].
\end{equation*}
Substituting into~\eqref{eq:app_kl_pre} yields
\begin{equation*}
\KL(Q_\phi\,\|\,P_{\mathrm{ref}}) \;=\; \KL(q_0\,\|\,p_0) + r\,\E_{Q_\phi}\int_0^1\norm{s_\phi(V_t,t;\veta,b)}^2\dif t \;=\; \cJ_{\mathrm{init}} + \cJ_{\mathrm{path}}.
\end{equation*}
For a diagonal covariance, the first term has the closed form
\begin{equation*}
\cJ_{\mathrm{init}} \;=\; \tfrac{1}{2}\bigl(\tr(\mSigma_\phi) + \norm{\vmu_\phi}^2 - Md_h - \log\det\mSigma_\phi\bigr).
\end{equation*}

\textit{Step 4: Marginal bound.}
The reference process starts at its stationary law, so its time-$1$ marginal is again $\cN(\mathbf{0},\mI)=p(\vv)$. The map $V\mapsto V_1$ is a measurable function of the path, and the data-processing inequality gives
\begin{equation*}
\KL\bigl(q_\phi(V_1)\,\|\,p(\vv)\bigr) \;\leq\; \KL(Q_\phi\,\|\,P_{\mathrm{ref}}).
\end{equation*}
By the chain rule for KL, the gap in this inequality is
\begin{equation*}
\E_{q_\phi(V_1)}\KL\bigl(Q_\phi(\,\cdot\mid V_1)\,\|\,P_{\mathrm{ref}}(\,\cdot\mid V_1)\bigr) \;\geq\; 0,
\end{equation*}
which vanishes if and only if the learned process, conditioned on its endpoint, coincides with the reference bridge. \Cref{cor:gap} assumes that this gap is at most $\Delta_\phi$.
\end{proof}

\subsection{Proof of branch identifiability}\label{app:proof_ident}

\restateIdent*

Besides the stated hypotheses, the proof uses that $E_\beta$ is three times continuously differentiable on each $\mathcal{U}_k$, so that nondegeneracy means $\mathbf{H}_k\succ 0$, and that the prior density $\Pi$ is continuous at every $u_k^{*}$. All integrals are over the finite-dimensional decoder coordinates, of dimension $D$, and we write them in $u$ for readability.

\begin{proof}
\textit{Step 1: Branches as minimizers.}
Every $u_k^{*}$ satisfies $\mathcal{R}[u_k^{*}]=0$ and $\mathcal{B}[u_k^{*}]=0$, so $E_\beta(u_k^{*};\veta)=0$. Since $E_\beta\geq 0$, each $u_k^{*}$ minimizes $E_\beta$ in its neighborhood $\mathcal{U}_k$.

\textit{Step 2: Mass outside the neighborhoods.}
By the separation assumption~\eqref{eq:rsep}, $E_\beta\geq\tfrac{\beta}{2}\delta(\veta)^2$ outside $\cup_k\mathcal{U}_k$. Hence, for a constant $C$ independent of $\beta$,
\begin{equation*}
\int_{u\notin\cup_k\mathcal{U}_k}\Pi(u)\,e^{-E_\beta(u;\veta)}\dif u \;\leq\; C\exp\bigl(-\tfrac{\beta}{2}\delta(\veta)^2\bigr),
\end{equation*}
which is exponentially small compared with the mass of each neighborhood in Step~3.

\textit{Step 3: Laplace expansion in each neighborhood.}
By the smoothness and Hessian assumptions, the standard finite-dimensional Laplace expansion \citep{kass1991laplace} gives, as $\beta\to\infty$,
\begin{equation*}
\int_{\mathcal{U}_k}\Pi(u)\,e^{-E_\beta(u;\veta)}\dif u \;=\; \Pi(u_k^{*})\,(2\pi)^{D/2}\,(\det \mathbf{H}_k)^{-1/2}\,\bigl(1 + \cO(\beta^{-1})\bigr).
\end{equation*}

\textit{Step 4: Normalization.}
Dividing each local mass by the total mass and using Step~2 gives the branch weights
\begin{equation*}
\rho_k^{*} \;=\; \frac{\Pi(u_k^{*})(\det \mathbf{H}_k)^{-1/2}}{\sum_j\Pi(u_j^{*})(\det \mathbf{H}_j)^{-1/2}}.
\end{equation*}
The Hessians grow with $\beta$, but the growth is common to all branches. At a fixed ratio $\gamma/\beta$, we have $\mathbf{H}_k = \beta\,(\mathbf{A}_k + \tfrac{\gamma}{\beta}\mathbf{G}_k)$ with $\mathbf{A}_k$ and $\mathbf{G}_k$ independent of $\beta$, so the factor $\beta^{-D/2}$ cancels in the ratio and $\rho_k^{*}$ does not depend on $\beta$. If the prior densities at the solutions are equal, the weights depend on the Hessians alone.
\end{proof}

The decomposition also quantifies why a single-branch variational family is insufficient.

\begin{corollary}[Reverse-KL gap of single-branch families]\label{cor:klgap}
Under the assumptions of \cref{prop:ident} with $K\geq 2$, let $q$ satisfy $q(\mathcal{U}_k)=1$ for some $k$. Then
\begin{equation*}
\liminf_{\beta\to\infty}\KL(q\,\|\,\pi_\beta) \;\geq\; \log\frac{1}{\rho_k^{*}} \;\geq\; \log\frac{1}{\max_j\rho_j^{*}} \;>\; 0 .
\end{equation*}
In particular, the gap is at least $\log K$ when the limiting weights are uniform.
\end{corollary}

\begin{proof}
Let $\rho_{\beta,k}=\pi_\beta(\mathcal{U}_k)$, so that $\rho_{\beta,k}\to\rho_k^{*}$ by \cref{prop:ident}, and let $\pi_\beta^{(k)}=\pi_\beta(\,\cdot\mid\mathcal{U}_k)$ be the target restricted to $\mathcal{U}_k$. On $\mathcal{U}_k$, $\dif\pi_\beta = \rho_{\beta,k}\,\dif\pi_\beta^{(k)}$, and therefore
\begin{equation*}
\KL(q\,\|\,\pi_\beta) \;=\; \KL\bigl(q\,\|\,\pi_\beta^{(k)}\bigr) + \log\frac{1}{\rho_{\beta,k}} \;\geq\; \log\frac{1}{\rho_{\beta,k}} .
\end{equation*}
Letting $\beta\to\infty$ gives the claim.
\end{proof}

Equality requires a perfect fit within the chosen basin. A $K$-component family can remove both terms, which is the content of \cref{thm:consistency}.

\subsection{Proof of the no-collapse guarantee}\label{app:proof_nocollapse}

\restateNoCollapse*

\begin{proof}
\textit{Step 1: Stationarity.}
Write $\bm{\rho}=(\rho_1,\dots,\rho_K)\in\Delta^{K-1}$. We work in $\bm{\rho}$ rather than in the logits of $\mathrm{MLP}_\psi$. The softmax is a diffeomorphism onto the interior of the simplex, so for an expressive $\mathrm{MLP}_\psi$ a stationary point in the logits is a constrained stationary point in $\bm{\rho}$. Component $k$ contributes the expected physics energy $\cJ_{\mathrm{phys}}^{(k)} = \E_{q_\phi(\vv\mid\veta,b=k)}[E_\beta(u;\veta)]$ and the bridge KL bound $\cJ_{\mathrm{ind}}^{(k)}=\cJ_{\mathrm{init}}^{(k)}+\cJ_{\mathrm{path}}^{(k)}\geq 0$, and we write $\cJ^{(k)}=\cJ_{\mathrm{phys}}^{(k)}+w_{\mathrm{kl}}\cJ_{\mathrm{ind}}^{(k)}$. Since $-H(\bm{\rho})=\sum_k\rho_k\log\rho_k$, the terms of~\eqref{eq:loss} that depend on $\bm{\rho}$ are
\begin{equation*}
\cJ(\bm{\rho}) \;=\; \sum_k\rho_k\,\cJ^{(k)} + w_{\mathrm{kl}}\sum_k\rho_k(\log\rho_k - \log\pi_{0,k}) + \lambda_{\mathrm{ent}}\sum_k\rho_k\log\rho_k + \mathrm{const}.
\end{equation*}
With a Lagrange multiplier $\nu$ for the constraint $\sum_k\rho_k=1$, a stationary point satisfies
\begin{equation}\label{eq:app_stationary}
\cJ^{(k)} + (w_{\mathrm{kl}}+\lambda_{\mathrm{ent}})(\log\rho_k + 1) - w_{\mathrm{kl}}\log\pi_{0,k} \;=\; \nu,\qquad k=1,\dots,K.
\end{equation}

\textit{Step 2: Gap between components.}
The decoder weights of components $k$ and $k'$ differ by $\mathbf{B}_k-\mathbf{B}_{k'}$, so the Lipschitz assumption gives $|\cJ_{\mathrm{phys}}^{(k)} - \cJ_{\mathrm{phys}}^{(k')}|\leq L_\mathcal{R}\norm{\mathbf{B}_k - \mathbf{B}_{k'}}_2\leq L_\mathcal{R}D_{\mB}$. The KL bounds are nonnegative, so $|\cJ_{\mathrm{ind}}^{(k)}-\cJ_{\mathrm{ind}}^{(k')}|\leq\bar\cJ_{\mathrm{ind}}$, and together
\begin{equation*}
\bigl|\cJ^{(k)} - \cJ^{(k')}\bigr| \;\leq\; L_\mathcal{R}\,D_{\mB} + w_{\mathrm{kl}}\,\bar\cJ_{\mathrm{ind}}.
\end{equation*}
If the hypernetwork output also differs between components, the same argument applies with $D_{\mB}$ replaced by the largest distance between the decoder weights of two components.

\textit{Step 3: Log-ratio bound.}
Subtracting~\eqref{eq:app_stationary} for $k'$ from that for $k$ and dividing by $w_{\mathrm{kl}}+\lambda_{\mathrm{ent}}$ gives
\begin{equation*}
\bigl|\log\rho_k - \log\rho_{k'}\bigr| \;\leq\; \frac{L_\mathcal{R}\,D_{\mB} + w_{\mathrm{kl}}\bigl(\bar\cJ_{\mathrm{ind}} + |\log(\pi_{0,k}/\pi_{0,k'})|\bigr)}{w_{\mathrm{kl}} + \lambda_{\mathrm{ent}}}.
\end{equation*}
The right-hand side is finite for a strictly positive prior, so every $\rho_k$ is positive at a stationary point.

\textit{Step 4: Uniform prior.}
For $\pi_{0,k}=1/K$, the prior term vanishes. Using $w_{\mathrm{kl}}+\lambda_{\mathrm{ent}}\geq\lambda_{\mathrm{floor}}$ and $w_{\mathrm{kl}}\leq w_{\mathrm{kl}}+\lambda_{\mathrm{ent}}$,
\begin{equation*}
\min_k\rho_k \;\geq\; \max_k\rho_k\,\exp\bigl(-L_\mathcal{R}D_{\mB}/\lambda_{\mathrm{floor}}-\bar\cJ_{\mathrm{ind}}\bigr) \;\geq\; \frac{1}{K}\exp\bigl(-L_\mathcal{R}D_{\mB}/\lambda_{\mathrm{floor}}-\bar\cJ_{\mathrm{ind}}\bigr),
\end{equation*}
where the last step uses $\max_k\rho_k\geq 1/K$.
\end{proof}

Solving~\eqref{eq:app_stationary} for $\rho_k$ gives the stationary weights
\begin{equation*}
\rho_k \;\propto\; \pi_{0,k}^{\,w_{\mathrm{kl}}/(w_{\mathrm{kl}}+\lambda_{\mathrm{ent}})}\exp\Bigl(-\frac{\cJ^{(k)}}{w_{\mathrm{kl}}+\lambda_{\mathrm{ent}}}\Bigr),
\end{equation*}
which is the tempered form stated after \cref{prop:nocollapse} once $\lambda_{\mathrm{ent}}$ has reached $\lambda_{\mathrm{floor}}$. The proposition bounds the mass of every component, and whether the components occupy distinct branches is a separate property, discussed after \cref{prop:nocollapse}.

\subsection{Proof of posterior consistency}\label{app:proof_consistency}

\restateConsistency*

Here $\varepsilon_\phi=\sup_k\TV\bigl(q_\phi(\,\cdot\mid\veta,k),\cN(\bar\vmu_k,\bar{\mSigma}_k)\bigr)$, where $(\bar\vmu_k,\bar{\mSigma}_k)$ are the Laplace mean and covariance of Step~1 below. The proof gives $\omega(\varepsilon)=C_2\bigl(\varepsilon\,(1+\log(1/\varepsilon))\bigr)^{1/2}$, and the constants $C_1$ and $C_2$ depend on $\delta(\veta)$, $\{\beta^{-1}\mathbf{H}_k\}$, and $K$ but not on $\beta$.

\begin{proof}
\textit{Step 1: Reference mixture.}
Let $(\bar\vmu_k,\bar{\mSigma}_k)$ be the Laplace mean and covariance of $\pi_\beta$ in $\mathcal{U}_k$, pulled back through the decoder to the whitened inducing space, and define
\begin{equation*}
\bar q_\beta(b,\vv\mid\veta) \;=\; \sum_{k=1}^K\rho_k^{*}\,\mathbf{1}[b=k]\,\cN(\vv;\bar\vmu_k,\bar{\mSigma}_k).
\end{equation*}
By Steps~3 and~4 of the proof of \cref{prop:ident}, $\bar q_\beta$ is the Laplace approximation of $\pi_\beta$ around the $K$ solutions. It matches $\pi_\beta$ to second order around each of them, so $\KL(\bar q_\beta\,\|\,\pi_\beta)=\cO(\beta^{-1})$ \citep{kass1991laplace}.

\textit{Step 2: A nearby member of the family.}
The family contains every categorical distribution and hence $\bm{\rho}^{*}$, and by assumption the bridge family matches each $\cN(\bar\vmu_k,\bar{\mSigma}_k)$ up to $\varepsilon_\phi$ in TV. The family therefore contains some $q^\dagger_\beta$ with $\TV(q^\dagger_\beta,\bar q_\beta)\leq K\varepsilon_\phi$. For bridge components with bounded density ratios to the Laplace Gaussians, a standard KL perturbation bound \citep[Lemma~2.7]{massart2007concentration} gives, for $\varepsilon_\phi$ small enough,
\begin{equation*}
\KL(q^\dagger_\beta\,\|\,\pi_\beta) \;\leq\; \KL(\bar q_\beta\,\|\,\pi_\beta) + R(\varepsilon_\phi),\qquad R(\varepsilon)\leq C_3\,\varepsilon\,\bigl(1+\log(1/\varepsilon)\bigr).
\end{equation*}

\textit{Step 3: Bound at the global minimizer.}
Since $\hat q_\beta$ minimizes $\KL(\,\cdot\,\|\,\pi_\beta)$ over the family, Pinsker's inequality and Steps~1 and~2 give
\begin{equation*}
\TV(\hat q_\beta,\pi_\beta) \;\leq\; \sqrt{\tfrac{1}{2}\KL(q^\dagger_\beta\,\|\,\pi_\beta)} \;\leq\; \sqrt{\tfrac{1}{2}\bigl(\cO(\beta^{-1})+R(\varepsilon_\phi)\bigr)} \;\leq\; C_1\beta^{-1/2} + \omega(\varepsilon_\phi),
\end{equation*}
where the last step uses $\sqrt{a+b}\leq\sqrt a+\sqrt b$ and $C_2=(C_3/2)^{1/2}$.

\textit{Step 4: Branch weights.}
Identifying each component of $\hat q_\beta$ with its basin, the weight $\hat\rho_{\beta,k}$ and the mass $\rho_{\beta,k}=\pi_\beta(\mathcal{U}_k)$ differ by at most $2\,\TV(\hat q_\beta,\pi_\beta)$. Since $\rho_{\beta,k}\to\rho_k^{*}$ by \cref{prop:ident}, Step~3 gives $\limsup_{\beta\to\infty}|\hat\rho_{\beta,k}-\rho_k^{*}|\leq 2\,\omega(\varepsilon_\phi)$, which vanishes as $\varepsilon_\phi\to0$.
\end{proof}

\restateGap*

\begin{proof}
Let $F(q)=\KL(q\,\|\,\pi_\beta)$, and let $\tilde F(q)$ be the same quantity with $\cJ_{\mathrm{ind}}$ replaced by its path-space bound, so that minimizing $\tilde F$ is equivalent to minimizing $-\cL$ with this replacement. By the chain rule for KL, $\tilde F-F$ is a $\bm{\rho}$-weighted average of bridge gaps, so $F\leq\tilde F\leq F+\Delta_\phi$ on the family. For the member $q^\dagger_\beta$ of Step~2 in the proof of \cref{thm:consistency},
\begin{equation*}
F(\tilde q_\beta) \;\leq\; \tilde F(\tilde q_\beta) \;\leq\; \tilde F(q^\dagger_\beta) \;\leq\; F(q^\dagger_\beta)+\Delta_\phi .
\end{equation*}
Pinsker's inequality and $\sqrt{a+b}\leq\sqrt a+\sqrt b$ then give
\begin{equation*}
\TV(\tilde q_\beta,\pi_\beta) \;\leq\; \sqrt{F(q^\dagger_\beta)/2} + (\Delta_\phi/2)^{1/2},
\end{equation*}
and the first term is bounded as in Step~3 of that proof.
\end{proof}

\subsection{Per-branch variance decomposition}\label{app:proof_calibration}

\begin{lemma}[Per-branch variance decomposition]\label{lem:calibration}
For any $\vx\in\Omega$ and fixed $\veta$,
\begin{equation*}
\Var_q\bigl[u(\vx)\mid\veta\bigr] \;=\; \sum_k\rho_k\,\Var_q\bigl[u(\vx)\mid\veta,b{=}k\bigr] + \sum_k\rho_k\bigl(\E_q[u(\vx)\mid\veta,b{=}k] - \bar u(\vx)\bigr)^2,
\end{equation*}
where $\bar u(\vx) = \sum_k\rho_k\,\E_q[u(\vx)\mid\veta,b{=}k]$.
\end{lemma}

\begin{proof}
This is the law of total variance with the discrete conditioning variable $b\sim\Cat(\bm{\rho})$,
\begin{equation*}
\Var_q[u(\vx)\mid\veta] \;=\; \E_b\bigl[\Var_q(u(\vx)\mid\veta,b)\bigr] + \Var_b\bigl[\E_q(u(\vx)\mid\veta,b)\bigr],
\end{equation*}
in which the variance over $b$ expands as written.
\end{proof}

The first term is the spread within the branches and the second the spread between the branch means. When the branch means are well separated, the second term dominates, and the variance of the mixture overstates the uncertainty of each solution, which is why we score every branch separately (\cref{sec:exp:setup}).

\subsection{Standard-PINN collapse}\label{app:proof_collapse}

\begin{remark}[Standard-PINN collapse, heuristic argument]\label{cor:collapse}
At $K{=}1$ with $\mB=\mathbf{0}$ and standard initialization, we give an informal argument that gradient-based optimization of the free energy~\eqref{eq:elbo} converges to a single basin.
\end{remark}

\textit{Argument.}\enspace
With $K{=}1$, $b$ is deterministic and $\cJ_{\mathrm{br}}=0$, so the objective reduces to
\begin{equation*}
\cJ \;=\; \E_{q_\phi}\bigl[E_\beta(u;\veta)\bigr] + w_{\mathrm{kl}}\KL\bigl(q_\phi(\vv\mid\veta)\,\|\,p(\vv)\bigr).
\end{equation*}
Without a branch bias, the decoder has a single parameterization, and under standard initialization its output is close to $u=\mathbf{0}$. Gradient descent on $\E[E_\beta]$ moves $u$ toward the basin whose minimizer is closest in this parameterization, and the local convexity of $E_\beta$ near each $u_k^{*}$ keeps the iterate in that basin. The argument is heuristic, since a proof that the gradient flow has a unique attractor would need assumptions on the loss landscape, such as a \L{}ojasiewicz condition, that we do not verify. It is consistent with the observation that all $20$ PINN seeds converge to the lower branch on Bratu, to the trivial solution on Allen--Cahn, and to conduction on Rayleigh--B\'enard.

\subsection{Sparse VFE recovery at \texorpdfstring{$K{=}1$}{K=1}}\label{app:proof_vfe}

\begin{lemma}[Sparse VFE recovery]\label{lem:vfe}
At $K{=}1$, the free energy~\eqref{eq:elbo} is the sparse VFE of \citet{titsias2009variational} with $-E_\beta$ as the data-fit term. Under the assumptions of \citet{burt2020convergence}, the KL divergence between the sparse and the exact posterior vanishes as $M\to\infty$, at a polynomial rate in $M$ for a Mat\'ern kernel.
\end{lemma}

\begin{proof}
At $K{=}1$, $q_\psi(b)$ is a point mass and $\cJ_{\mathrm{br}}=0$, so
\begin{equation*}
\cL_{K=1}(\veta) \;=\; -\E_{q_\phi}\bigl[E_\beta(u;\veta)\bigr] - \KL\bigl(q_\phi(\vv\mid\veta)\,\|\,p(\vv)\bigr),
\end{equation*}
which is the sparse VFE with $-E_\beta$ in place of the expected log-likelihood. The bound of \citet{burt2020convergence} on the KL divergence between the sparse and the exact posterior is controlled by the tail sum of the kernel eigenvalues beyond the $M$-th. For a Mat\'ern kernel on a bounded domain, these eigenvalues decay polynomially, and faster for smoother kernels, which gives a polynomial rate for the Mat\'ern-$5/2$ kernel of our latent GP. We state the rate qualitatively because its constants depend on the input measure and on the placement of the inducing points, which the amortized setting does not control.
\end{proof}

\subsection{Deflation equivalence}\label{app:proof_deflation}

\begin{corollary}[Deflation equivalence]\label{cor:deflation}
Let the decoder weights of component $k$ be $\vw_k = \cH_\theta(\veta,k,h) + \mathbf{B}_k$. Assume that (i) the rows $\{\mathbf{B}_k\}_{k=1}^K$ are mutually orthogonal with $\norm{\mathbf{B}_k}_2=s_B$, (ii) $\norm{\cH_\theta(\veta,k,h)-\cH_\theta(\veta,k',h)}_2\leq\zeta<s_B\sqrt{2}$ for all $k\neq k'$, and (iii) $\norm{D_\theta(\,\cdot\,;\vw)-D_\theta(\,\cdot\,;\vw')}_{L^2}\geq c\,\norm{\vw-\vw'}_2$ for some $c>0$ on the relevant weight neighborhood. Then, for all $k\neq k'$,
\begin{equation*}
\norm{u_k-u_{k'}}_{L^2} \;\geq\; c\,\bigl(s_B\sqrt{2}-\zeta\bigr) \;>\; 0 .
\end{equation*}
\end{corollary}

\begin{proof}
For $k\neq k'$, orthogonality gives $\norm{\mathbf{B}_k - \mathbf{B}_{k'}}_2 = (\norm{\mathbf{B}_k}_2^2 + \norm{\mathbf{B}_{k'}}_2^2)^{1/2} = s_B\sqrt{2}$. By the reverse triangle inequality and (ii),
\begin{equation*}
\norm{\vw_k - \vw_{k'}}_2 \;\geq\; \norm{\mathbf{B}_k - \mathbf{B}_{k'}}_2 - \zeta \;=\; s_B\sqrt{2} - \zeta \;>\; 0,
\end{equation*}
and (iii) turns this into the stated separation of the fields.
\end{proof}

The lower bound in (iii) is essential, since an upper Lipschitz bound would only limit how far apart the components can be. The result is a soft form of the deflation of \citet{farrell2015deflation}, with effective radius $c\,(s_B\sqrt{2}-\zeta)$. Deflation multiplies the residual by a factor such as $1+\norm{u-u_j^{*}}^{-q}$ with $q\geq 1$, which diverges as $u\to u_j^{*}$ and repels the solver from known solutions. In \textsc{BRAID}, the separation between components comes from the geometry of the branch biases. The residual is left unchanged, except that for convection it is deflated against the conduction state, which is not a target branch (\cref{app:algorithm}).

\subsection{The theory on an exactly computable example}\label{app:theory_exact}

\begin{figure}[t]
\centering
\includegraphics[width=\textwidth]{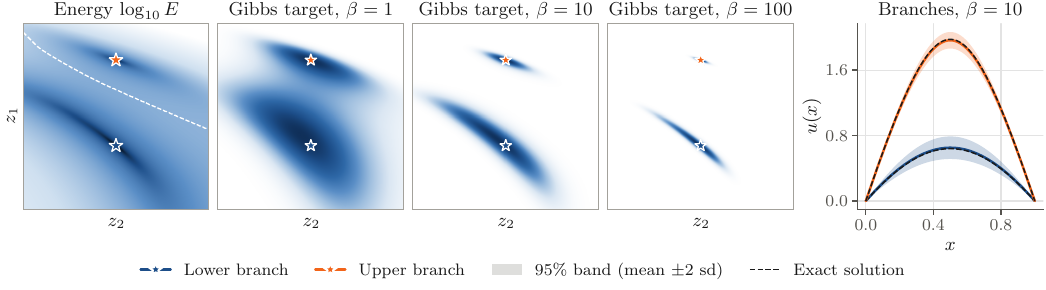}
\caption{%
\textbf{Exact Gibbs target on a two-parameter Bratu 1D decoder.} Left: physics energy over the two latent coordinates. Middle: the Gibbs target at increasing $\beta$, which concentrates on the two branches (\cref{prop:ident}). Right: the decoded branches at $\beta=10$ against the exact solutions.}
\label{fig:gibbs_landscape}
\end{figure}

\begin{figure}[t]
\centering
\includegraphics[width=\textwidth]{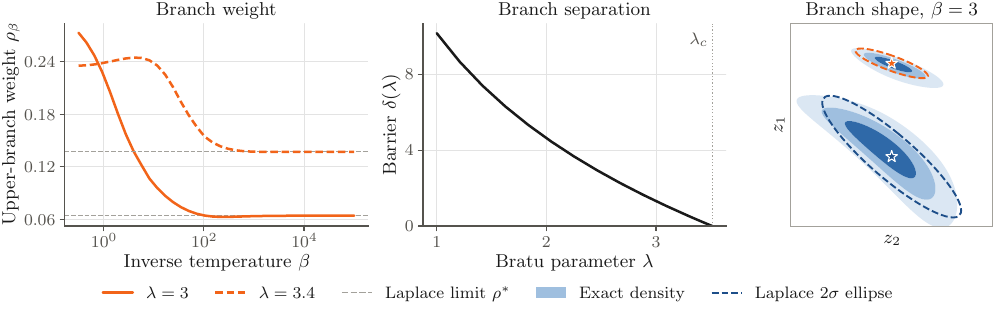}
\caption{%
\textbf{Theory curves for the same decoder.} Left: upper-branch weight of the Gibbs target against $\beta$, which converges to the Laplace limit (\cref{prop:ident}). Middle: energy barrier between the branches, which closes at the fold $\lambda_c$. Right: exact density within each branch at $\beta=3$ against its Laplace approximation.}
\label{fig:theory_curves}
\end{figure}

In this section, we compute the quantities of \cref{sec:theory} exactly for Bratu 1D on a two-parameter decoder $\vz\mapsto u_\theta(z_1)+s_2\,z_2\sin(\pi x)$, with a fixed scale $s_2$, whose image contains both exact branches. On this decoder, the Gibbs target, its branch weights, and the energy barrier between the branches can be computed on a grid in $\vz=(z_1,z_2)$, without any variational approximation. \Cref{fig:gibbs_landscape} shows that the target condenses onto the two branches as $\beta$ grows, as \cref{prop:ident} states. \Cref{fig:theory_curves} shows that the branch weights of the target for this fixed decoder converge to the Laplace limit of \cref{prop:ident}, and that the barrier between the branches closes at the fold, where the separation condition of \cref{prop:ident} fails. At moderate $\beta$, the density within each branch is curved and departs from its Gaussian Laplace approximation, which is the regime in which a family richer than a Gaussian is useful (\cref{sec:method:variational}).

\section{Amortization Gap}\label{app:amort}

In this appendix, we bound the loss in the free energy caused by amortizing the variational posterior over the parameter.

\begin{proposition}[Amortization gap]\label{prop:amort}
Let $q^{*}_{\veta}$ be the optimal non-amortized variational posterior at fixed $\veta$, and let $q_\phi(\,\cdot\mid\veta)$ be the amortized family parameterized by a hypernetwork with $n_\phi$ parameters. Assume that $\veta\mapsto q^{*}_{\veta}$ is $\alpha$-H\"older in total variation on a bounded set $\cE\subset\R^{p}$. Then, up to logarithmic factors in $n_\phi$,
\begin{equation*}
\sup_{\veta\in\cE}\bigl[\cL(q^{*}_{\veta}) - \cL\bigl(q_\phi(\,\cdot\mid\veta)\bigr)\bigr] \;\leq\; C\,n_\phi^{-\alpha/p}.
\end{equation*}
\end{proposition}

\begin{proof}
For a bounded energy, the standard perturbation bound \citep{bamler2017perturbative} gives
\begin{equation*}
\cL(q^{*}_{\veta}) - \cL\bigl(q_\phi(\,\cdot\mid\veta)\bigr) \;\leq\; C_0\,\TV\bigl(q_\phi(\,\cdot\mid\veta),q^{*}_{\veta}\bigr),
\end{equation*}
where $C_0$ depends on the range of the energy. A ReLU network with $n_\phi$ parameters approximates an $\alpha$-H\"older function on a bounded domain in $\R^{p}$ to sup-norm error $\cO\bigl((n_\phi/\log n_\phi)^{-\alpha/p}\bigr)$ \citep{yarotsky2017error}, and composing the two bounds gives the result. Our benchmarks amortize over a scalar parameter ($p=1$), for which this rate is most favorable.
\end{proof}

\section{Training Algorithm}\label{app:algorithm}

In this appendix, \cref{alg:train} summarizes the joint training of \textsc{BRAID} (\cref{sec:method:freeenergy}).

\begin{algorithm}[h]
\caption{Joint training of \textsc{BRAID}.}\label{alg:train}
\small
\begin{algorithmic}[1]
\REQUIRE Pretrained decoder weights $\bar{\vw}$, initialized branch biases, and the schedules of $w_{\mathrm{kl}}$ and $\lambda_{\mathrm{ent}}$ (\cref{app:schedule})
\FOR{$n=1,\ldots,N_{\mathrm{train}}$}
\STATE Draw $\veta_1,\ldots,\veta_{N_\eta}$ uniformly from the parameter range, and set $\bm{\rho}_j\leftarrow\softmax(\mathrm{MLP}_\psi(\veta_j))$
\FOR{all pairs $(j,k)$ with $j\le N_\eta$ and $k\le K$, in one batch}
\STATE $(\vmu_\phi,\mSigma_\phi)\leftarrow\mathrm{AmortNet}_\phi(\veta_j,k)$, $\ V\sim\cN(\vmu_\phi,\mSigma_\phi)$
\STATE $\cJ_{\mathrm{init}}\leftarrow\KL\bigl(\cN(\vmu_\phi,\mSigma_\phi)\,\|\,\cN(\mathbf{0},\mI)\bigr)$, $\ \cJ_{\mathrm{path}}\leftarrow 0$
\FOR{$i=0,\ldots,N_{\mathrm{sde}}{-}1$}
\STATE $s_i\leftarrow s_\phi(V,t_i;\veta_j,k)$, $\ \cJ_{\mathrm{path}}\leftarrow\cJ_{\mathrm{path}}+r\norm{s_i}^2\Delta t$
\STATE $V\leftarrow e^{-r\Delta t}V+2(1-e^{-r\Delta t})\,s_i+\sqrt{1-e^{-2r\Delta t}}\,\bm{\xi}_i$, $\ \bm{\xi}_i\sim\cN(\mathbf{0},\mI)$
\ENDFOR
\STATE Sample $h$ from the sparse GP conditional at $(\veta_j,k)$ given $\va=(\mI_{d_h}\otimes\mL)V$
\STATE $\bm{\Delta}\leftarrow\mathrm{HyperNet}(\veta_j,k,h)$, $\ u\leftarrow D_\theta\bigl(\,\cdot\,;\bar{\vw}+\bm{\Delta}+\mathbf{B}_k(\veta_j)\bigr)$
\STATE $\cJ_{jk}\leftarrow E_\beta(u;\veta_j)+w_{\mathrm{kl}}\bigl(\cJ_{\mathrm{init}}+\cJ_{\mathrm{path}}\bigr)+\lambda_{\mathrm{hyp}}\norm{\bm{\Delta}}^2$
\ENDFOR
\STATE $\cJ\leftarrow N_\eta^{-1}\sum_j\bigl[\sum_k\rho_{jk}\,\cJ_{jk}+w_{\mathrm{kl}}\KL(\bm{\rho}_j\,\|\,\bm{\pi}_0)-\lambda_{\mathrm{ent}}H(\bm{\rho}_j)\bigr]$
\STATE Take a gradient step on $\cJ$ in every parameter that is not frozen
\ENDFOR
\end{algorithmic}
\end{algorithm}

Here $\Delta t=1/N_{\mathrm{sde}}$, and $E_\beta$ is estimated by means over the interior and boundary collocation points. The expectation over branches is exact, since every component is evaluated and weighted by $\rho_{jk}$. The hypernetwork $\cH_\theta$ of \cref{sec:method:model} corresponds to $\bar{\vw}+\bm{\Delta}$, and the branch bias depends on $\veta$ for Bratu and convection and is constant for Allen--Cahn. For Allen--Cahn and convection, the decoder and the branch bias are frozen (\cref{tab:config}). For convection, the residual is multiplied by $1+\sigma_d^2/\bar U^2$, where $\bar U$ is the root-mean-square velocity and $\sigma_d$ is a fixed scale. This factor deflates the conduction state \citep{farrell2015deflation} without removing any other solution (\cref{app:proof_deflation}).

\section{Experimental Details}\label{app:details}

\subsection{Architecture and configuration}\label{app:config}

\Cref{tab:config} lists the per-system settings of the final runs, and \cref{tab:architecture} lists the networks shared by all systems.

\paragraph{Latent GP.}
The latent GP has $M=32$ inducing points ($48$ for Bratu 2D) in the input space $(\veta,b)$. The parameter coordinates of the inducing inputs are initialized from $\cN(0,0.5^2)$, and their branch coordinates cycle through the one-hot indicators, so that every branch receives inducing points. The inducing inputs and the kernel hyperparameters are learned, and the kernel is the product of a Mat\'ern-$5/2$ kernel in $\veta$ and a kernel over the one-hot branch indicator (\cref{sec:method:model}).

\paragraph{Inducing variables.}
An exact GP treatment of the latent is not available here. The latent function is queried at a new parameter value at every training step, so a posterior over its values would have to be defined jointly over an unbounded and growing set of inputs. Inducing variables \citep{titsias2009variational} summarize the function by $M$ variables shared across all inputs. Their whitened form is the fixed-dimensional object on which the bridge acts, and the cost per step is $\cO(M^3)$, independent of the number of steps.

\paragraph{Depth.}
The construction extends to a deep GP with $L$ layers \citep{damianou2013deep,salimbeni2017doubly}, in which case the bridge acts jointly on the whitened inducing variables of all layers. All experiments use $L=1$, since the hypernetwork and the decoder supply the nonlinearity.

\paragraph{Decoders.}
On Bratu and Allen--Cahn, the decoder is a multilayer perceptron on random Fourier features \citep{rahimi2007random}. On Rayleigh--B\'enard convection, it is a Fourier--Chebyshev basis whose velocity is written through a vector potential with wall factors, so that incompressibility, the wall conditions, and horizontal periodicity hold exactly.

\begin{table}[t]
\centering
\caption{Configuration of the final runs. Common to all systems: $N_{\mathrm{sde}}=8$, $r=1$, a uniform branch prior, and Adam. $M=32$ inducing points, $48$ for Bratu 2D. Decoder: random-Fourier-feature MLP (Fourier) or Fourier--Chebyshev basis. Entropy: initial weight / $\lambda_{\mathrm{floor}}$. Init.: steps of branch initialization, followed on convection by Gauss--Newton (GN). Frozen: parts fixed during joint training. $\gamma$ follows \eqref{eq:energy} and is twice the boundary weight in the code configuration files.}
\label{tab:config}
\footnotesize
\setlength{\tabcolsep}{3pt}
\begin{tabular}{@{}lccccccccc@{}}
\toprule
System & Range & $K$ & $d_h$ & Decoder & $\beta$ / $\gamma$ & Entropy & Init. & Joint steps & Frozen \\
\midrule
Bratu 1D & $[1.5, 3]$ & 2 & 16 & Fourier 128/64 & 0.05 / 10 & 0.1 / 0.02 & 3000 & 32000 & --- \\
Allen--Cahn & $[0.005, 0.02]$ & 2 & 8 & Fourier 256/128 & 0.1 / 20 & 0.05 / 0.005 & 1500 & 16000 & decoder, bias \\
Bratu 2D & $[3, 6.5]$ & 2 & 16 & Fourier 512/256 & 0.05 / 10 & 0.1 / 0.02 & 3000 & 32000 & --- \\
RB 2D & $[4500, 5500]$ & 3 & 16 & basis $16\times20$ & 0.2 / 10 & 0.2 / 0.01 & 6000 + GN & 4000 & decoder, bias \\
RB 3D & $[4500, 5500]$ & 3 & 16 & basis $6\times6\times10$ & 0.2 / 10 & 0.2 / 0.01 & 500 + L-BFGS + GN & 2000 & decoder, bias \\
\bottomrule
\end{tabular}
\end{table}

\begin{table}[t]
\caption{Networks shared by all systems.}\label{tab:architecture}\centering\small
\begin{tabular}{@{}ll@{}}
\toprule
\textbf{Component} & \textbf{Specification}\\
\midrule
$\mathrm{MLP}_\psi$ (branch posterior) & two hidden layers of width 64, SiLU\\
$\mathrm{AmortNet}_\phi$ (bridge initial law) & two hidden layers of width 128, SiLU, outputs mean and log-variance\\
$\mathrm{ScoreNet}_\phi$ (score network) & MLP with two hidden layers of width 256 and layer normalization\\
& sinusoidal time embedding (dimension 32), MLP embedding of $(\veta,b)$ (dimension 64)\\
$\mathrm{HyperNet}$ (weight generator) & two hidden layers of width 128, SiLU, zero-initialized output layer\\
Optimizer & Adam, learning rate $10^{-3}$ (lower on convection), default moment parameters\\
\bottomrule
\end{tabular}
\end{table}

\subsection{Training schedule}\label{app:schedule}

Training proceeds in the three stages of \cref{sec:method:freeenergy}, with the numbers of steps in \cref{tab:config}. Decoder pretraining fits the decoder to the physics at a nominal parameter value, using only the boundary conditions for Allen--Cahn, where the trivial solution $u=0$ would otherwise attract it. Branch initialization then fits each component to a distinct generic initial guess, such as a fixed amplitude or an analytic roll mode for convection. On convection, each component is subsequently solved by Gauss--Newton on the physics residual at three Rayleigh numbers, and the resulting branch tables are interpolated in between. If two components differ by less than 10\%, the initialization is repeated with more distinct initial guesses. Joint training minimizes~\eqref{eq:loss} over the parameter range as in \cref{alg:train}, keeping the decoder and branch bias fixed for Allen--Cahn and convection (\cref{tab:config}). The KL weight rises over the first 30\% of the steps, and the entropy weight decays from its initial value to $\lambda_{\mathrm{floor}}$ over the first half and stays there, so the entropy term is active throughout.

On Allen--Cahn and convection, the branch-bias table is initialized at random, since with exactly symmetric initialization the components receive identical gradients on symmetric problems such as Allen--Cahn and never separate. On Bratu, the bias starts at zero, and the distinct initial guesses separate the components. The learned biases provide the symmetry breaking whose diameter $D_{\mB}$ enters \cref{prop:nocollapse}. The objective also carries the small penalty $\lambda_{\mathrm{hyp}}\norm{\bm{\Delta}}^2$ on the hypernetwork output of each component (\cref{alg:train}). It enters the per-component cost $\cJ^{(k)}$ of \cref{app:proof_nocollapse} alongside the physics energy, so the explicit bound of \cref{prop:nocollapse} gains the term $\lambda_{\mathrm{hyp}}\max_k\norm{\bm{\Delta}_k}^2/\lambda_{\mathrm{floor}}$ in its exponent.

\subsection{PDE definitions}

\paragraph{Bratu equation.}
$-\nabla^2 u = \lambda\,e^u$ on $\Omega = [0,1]^d$ with homogeneous Dirichlet data $u=0$ on $\partial\Omega$.
For $d=1$, two solutions exist for $0<\lambda<\lambda_c\approx 3.514$, and for $d=2$ the fold is at $\lambda_c\approx 6.808$.
The two branches meet at the fold, so the amplitude gap between them is smallest there and widens as $\lambda$ decreases. In 1D, the upper branch is about fifteen times larger than the lower one at $\lambda=1.5$ and about three times larger at $\lambda=3.0$, so a single amortized model must cover a wide dynamic range.

\paragraph{Allen--Cahn equation.}
$-\varepsilon u_{xx} + u(u^2-1) = 0$ on $\Omega=[0,1]$ with homogeneous Dirichlet data $u(0)=u(1)=0$, where $\varepsilon$ sets the width of the transition layers.
The trivial state $u\equiv 0$ solves this problem for every $\varepsilon$, and pairs of nontrivial solutions $\pm u_n$ with $n-1$ interior zeros bifurcate from it at $\varepsilon=1/(n\pi)^2$. The problem therefore has $5$, $7$, and $9$ solutions at $\varepsilon=0.02$, $0.01$, and $0.005$. We take the mirror pair $\pm u_1$, related by the exact symmetry $u\mapsto -u$, as the $K{=}2$ target branches.
Because $u\equiv 0$ is an exact zero of the residual, the physics energy alone cannot penalize it, and it strongly attracts residual minimization, which explains the failure of the PINN baselines in \cref{sec:exp:recovery}. By the exact symmetry, equal branch weights are the correct answer on this problem.

\paragraph{Rayleigh--B\'enard convection.}
The steady Boussinesq system in perturbation form, on $\Omega=[0,4]\times[0,1]$ in 2D or $[0,2]^2\times[0,1]$ in 3D,
\begin{align*}
\nabla\cdot\mathbf{v} &= 0,\\
(\mathbf{v}\cdot\nabla)\mathbf{v} + \nabla p - \Pr\nabla^2\mathbf{v} - \Pr\,\Ra\,T\,\hat{\mathbf{e}}_z &= 0,\\
(\mathbf{v}\cdot\nabla)T - v_z - \nabla^2 T &= 0,
\end{align*}
with $\Pr=1$, no-slip velocity conditions at the top and bottom plates, periodic conditions in the horizontal directions, and $T$ written as a perturbation about the conductive profile so that $T=0$ at both plates.
The conductive state $\mathbf{v}\equiv\mathbf{0}$, $T\equiv 0$ is then an exact solution for every $\Ra$. Above the critical value $\Ra_c\approx 1708$ for no-slip plates, it loses stability and steady convection patterns coexist with it.
As with Allen--Cahn, conduction is an exact zero of the residual, so a solver driven by the residual alone can settle on it.
The $K{=}3$ target branches are convecting states, namely rolls with $n=1$, $2$, and $3$ wavelengths across the box in 2D, and rolls along $x$, rolls along $y$, and square cells in 3D. Convergence to conduction counts as failure.

\subsection{Reference solutions}\label{app:refs}

No solution data enters training. Reference solutions are used only for evaluation and are computed independently of any trained model by the solvers in \cref{tab:refs}. The 3D rolls are the 2D rolls extended along the third direction, which are exact steady states of the 3D equations. At $\Ra=5000$, two steady states with one wavelength coexist in 2D, and the target is the one that exists over the whole parameter range.

\begin{table}[t]
\caption{Reference solvers. Evaluation grids are fixed.}\label{tab:refs}\centering\small
\begin{tabular}{@{}lll@{}}
\toprule
\textbf{System} & \textbf{Reference solver} & \textbf{Accuracy check}\\
\midrule
Bratu 1D & closed form & exact\\
Allen--Cahn 1D & \texttt{solve\_bvp}, tolerance $10^{-9}$ & every solution computed\\
Bratu 2D & Newton, Chebyshev collocation ($48^2$) & agrees with $64^2$ to about $10^{-9}$\\
RB 2D & Dedalus v3, Fourier--Chebyshev, Newton & Nusselt number as in \citet{wen2022steady}\\
RB 3D, rolls & 2D rolls extended in the third direction & exact steady state\\
RB 3D, square cells & Dedalus, Fourier$^2$--Chebyshev, Newton & residual $2\times10^{-14}$\\
\bottomrule
\end{tabular}
\end{table}

\subsection{Branch matching, metrics, and calibration}\label{app:protocol}

\paragraph{Branch matching.}
Each prediction is assigned to its nearest reference branch in relative $L^2$, and a branch counts as recovered when a prediction is assigned to it with relative $L^2$ error below $0.9$. The assignment step matters near the Bratu fold, where the two branches differ by only a factor of about three in amplitude, so that a prediction on the lower branch would fall inside the tolerance of the upper one if each branch were tested separately. The threshold excludes the trivial solution, whose relative error is exactly $1$. On convection, errors are taken up to the translations and reflections of each pattern, which leave the equations invariant. The effective number of components $K_{\mathrm{eff}}$ counts the components that remain after merging those whose means differ by less than 10\%.

\paragraph{Metrics.}
$L^2$ is the relative error $\norm{\hat u - u}_2/\norm{u}_2$ of the mean against the matched branch. CRPS is the empirical continuous ranked probability score of the raw predictive samples. NLL is the Gaussian negative log-likelihood, and coverage is the empirical coverage of the $90\%$ predictive interval. The all-branch error of \cref{tab:seeds} averages the relative error over the target branches and scores a missed branch as $1$.

\paragraph{Temperature.}
Before NLL and coverage are computed, the predictive spread of every method is rescaled by one temperature $\tau = \sqrt{\E[(y-\mu)^2/\sigma^2]}$, clipped at $\tau\geq1$. The temperature is fitted against reference solutions on one half of the evaluation parameter values, taken alternately, and applied to the other half, so that it is never fitted at the values where it is scored. Point metrics and CRPS do not use it, and \cref{tab:uq} also reports the raw coverage.

\paragraph{Channels and aggregation.}
Convection metrics use the physical channels $(v_x,v_z,T)$ in 2D and $(v_x,v_y,v_z,T)$ in 3D. The pressure is determined only up to an additive constant, so including it would count a gauge offset as error. Each reported value is a mean over the evaluation parameter values, given as mean and standard deviation over seeds.

\subsection{Baselines}\label{app:baselines}

All baselines are physics-only and share one optimization protocol, so that differences reflect the method rather than the budget. Each is trained with Adam at learning rate $10^{-3}$ and then L-BFGS with a strong-Wolfe line search, with gradient clipping at $1.0$, Xavier-normal initialization, and $\tanh$ activations. MC-Dropout omits the L-BFGS stage, since the dropout mask makes the objective stochastic, which the line search does not handle. The PINN backbone is a width-$128$, depth-$5$ network on the 1D and 2D problems and a width-$256$, depth-$6$ network on Rayleigh--B\'enard. The uncertainty-aware variants differ only in how the predictive distribution is formed. MC-Dropout applies dropout with rate $0.05$ on every hidden activation and keeps it active at test time, the deep ensemble uses members of different widths, and the Laplace-PINN uses a last-layer Laplace approximation with prior precision $1$, computed in double precision. Every method is scored with the same functions and against the same references as \textsc{BRAID}.

\paragraph{PI-FNO.}
The operator baseline is trained on residual and boundary terms only, taking grid coordinates and a normalized parameter channel as input. Following standard practice for physics-informed operator learning, residuals are evaluated by finite differences on the output grid, with fourth-order central stencils for Bratu and Allen--Cahn and second-order stencils with periodic wrapping and masked wall planes for Rayleigh--B\'enard. Boundary conditions on the Rayleigh--B\'enard systems are enforced by construction.

\paragraph{Deflation.}
Deflation does not reach the later branches unaided, so each stage after the first starts from a per-branch template, which on convection is the reference field itself. The deflation results on convection are therefore an upper bound on what unsupervised deflation achieves. Its per-branch errors use the same nearest-branch assignment as every other method. No reference field enters the training of \textsc{BRAID} on any system.

\subsection{Compute}\label{app:compute}

The final runs use PyTorch 2.7.1, on CPU for the one-dimensional systems and on one NVIDIA A40 GPU with CUDA 12.6 for Bratu 2D and convection, which runs in double precision. Training one model takes about one hour for the one-dimensional systems, one and a half hours for Bratu 2D, and six to eleven hours for convection.

\subsection{Newton refinement}\label{app:refinement}

The branch means of \textsc{BRAID} are good initial guesses for a standard Newton solve on the discretized equations. Such refinement is common practice and not part of the method, and all results in \cref{sec:experiments} are reported without it. We start Newton's method from each branch mean at every evaluation parameter, repeat the solve at $1.5$ times the resolution from the refined field, and use the norm of the difference between the two solutions as an error estimate. For each branch, Newton's method reaches the same root from the means of all seeds. \Cref{tab:refined} reports the accuracy of the refined fields and the scores of the predictive distribution built from the error estimate alone, without a fitted temperature.

\begin{table}[t]
\centering
\caption{Newton refinement of the \textsc{BRAID} branch means: relative $L^2$ error of the refined field and scores of the predictive distribution scaled by the error estimate. RB 3D is refined on a second-order finite-volume grid.}
\label{tab:refined}
\footnotesize
\setlength{\tabcolsep}{3.5pt}
\begin{tabular}{@{}lcccc@{}}
\toprule
System & $L^2$\,$\downarrow$ & Cov.\,(0.90) & NLL\,$\downarrow$ & CRPS\,$\downarrow$ \\
\midrule
Bratu 1D & $1.9\mathrm{e}{-11}$ & 0.96 & $-27.2$ & $2.1\mathrm{e}{-11}$ \\
Allen--Cahn & $7.8\mathrm{e}{-12}$ & 0.99 & $-27.5$ & $3.7\mathrm{e}{-12}$ \\
Bratu 2D & $6.1\mathrm{e}{-6}$ & 0.96 & $-12.4$ & $3.3\mathrm{e}{-6}$ \\
RB 2D & $1.7\mathrm{e}{-10}$ & 1.00 & $-23.0$ & $3.3\mathrm{e}{-10}$ \\
RB 3D & $2.9\mathrm{e}{-3}$ & 0.99 & $-5.1$ & $4.7\mathrm{e}{-3}$ \\
\bottomrule
\end{tabular}
\end{table}

\section{Ablation Study}\label{app:ablation}

In this section, we report the ablations summarized in \cref{sec:exp:uq} and the per-seed results of the final runs. \Cref{tab:ablation} changes one setting of the final configuration at a time on Bratu 1D. Several components, distinct initial guesses, and a parameter-dependent branch bias are each necessary to recover the upper branch, and surplus components duplicate a branch and are merged. A Gaussian $q_\phi$ per branch and a single bridge step give similar results on this benchmark. \Cref{tab:beta} varies the inverse temperature, and \cref{tab:seeds} lists every seed of the final runs.

\begin{table}[t]
\centering
\caption{Ablations on Bratu 1D, each changing one setting of the final configuration (three seeds each). Found: seeds that recover both branches at every $\lambda$. $K_{\mathrm{eff}}$: components after merging. $L^2$: over the seeds that recover the branch. Cov.: held-out 90\% coverage.}
\label{tab:ablation}
\footnotesize
\setlength{\tabcolsep}{2.5pt}
\begin{tabular}{@{}lccccc@{}}
\toprule
Variant & Found & $K_{\mathrm{eff}}$ & $L^2$ lower & $L^2$ upper & Cov.\ \\
\midrule
Full model & 3/3 & 2 & \ms{$2.6\mathrm{e}{-3}$}{$\pm 0.7\mathrm{e}{-3}$} & \ms{$7.3\mathrm{e}{-4}$}{$\pm 3.2\mathrm{e}{-4}$} & \ms{$0.76$}{$\pm 0.01$} \\
$K=1$ (\textsc{BRAID}-1) & 0/3 & 1 & \ms{$2.1\mathrm{e}{-3}$}{$\pm 0.7\mathrm{e}{-3}$} & --- & \ms{$0.75$}{$\pm 4\mathrm{e}{-3}$} \\
$K=3$ (one surplus) & 3/3 & 2 & \ms{$2.1\mathrm{e}{-3}$}{$\pm 0.8\mathrm{e}{-3}$} & \ms{$6.9\mathrm{e}{-4}$}{$\pm 7.2\mathrm{e}{-4}$} & \ms{$0.80$}{$\pm 0.05$} \\
$K=4$ (two surplus) & 3/3 & 2 & \ms{$2.4\mathrm{e}{-3}$}{$\pm 1.1\mathrm{e}{-3}$} & \ms{$6.8\mathrm{e}{-4}$}{$\pm 7.3\mathrm{e}{-4}$} & \ms{$0.78$}{$\pm 0.02$} \\
Identical initial guesses & 0/3 & 1 & \ms{$2.3\mathrm{e}{-3}$}{$\pm 0.6\mathrm{e}{-3}$} & --- & \ms{$0.76$}{$\pm 0.01$} \\
Gaussian $q_\phi$ per branch & 3/3 & 2 & \ms{$3.2\mathrm{e}{-3}$}{$\pm 2.0\mathrm{e}{-3}$} & \ms{$7.9\mathrm{e}{-4}$}{$\pm 5.7\mathrm{e}{-4}$} & \ms{$0.81$}{$\pm 0.06$} \\
$N_{\mathrm{sde}}=1$ & 3/3 & 2 & \ms{$2.7\mathrm{e}{-3}$}{$\pm 0.9\mathrm{e}{-3}$} & \ms{$8.7\mathrm{e}{-4}$}{$\pm 5.6\mathrm{e}{-4}$} & \ms{$0.76$}{$\pm 0.01$} \\
Entropy floor $0$ & 3/3 & 2 & \ms{$2.4\mathrm{e}{-3}$}{$\pm 0.6\mathrm{e}{-3}$} & \ms{$8.4\mathrm{e}{-4}$}{$\pm 4.4\mathrm{e}{-4}$} & \ms{$0.77$}{$\pm 0.01$} \\
Constant branch bias & 0/3 & 1/2 & \ms{$0.014$}{$\pm 0.013$} & --- & \ms{$0.80$}{$\pm 0.09$} \\
\bottomrule
\end{tabular}
\end{table}

\begin{table}[t]
\centering
\caption{Sensitivity to $\beta$ on Bratu 1D, scaled by $0.25$ to $4$ with $\gamma/\beta$ fixed (three seeds each). Columns as in \cref{tab:ablation}. $\tau$: fitted temperature.}
\label{tab:beta}
\footnotesize
\setlength{\tabcolsep}{3.5pt}
\begin{tabular}{@{}lcccccc@{}}
\toprule
$\beta$ & Found & $L^2$ lower\,$\downarrow$ & $L^2$ upper\,$\downarrow$ & $\rho$ & Cov. & $\tau$ \\
\midrule
$\times0.25$ & 3/3 & \ms{$2.9\mathrm{e}{-3}$}{$\pm 0.5\mathrm{e}{-3}$} & \ms{$6.8\mathrm{e}{-4}$}{$\pm 7.7\mathrm{e}{-4}$} & 0.50 & \ms{$0.81$}{$\pm 0.03$} & \ms{$382$}{$\pm 499$} \\
$\times0.5$ & 3/3 & \ms{$2.6\mathrm{e}{-3}$}{$\pm 0.3\mathrm{e}{-3}$} & \ms{$7.4\mathrm{e}{-4}$}{$\pm 6.8\mathrm{e}{-4}$} & 0.50 & \ms{$0.80$}{$\pm 0.01$} & \ms{$147$}{$\pm 63$} \\
$\times1$ & 3/3 & \ms{$2.9\mathrm{e}{-3}$}{$\pm 0.4\mathrm{e}{-3}$} & \ms{$6.1\mathrm{e}{-4}$}{$\pm 5.0\mathrm{e}{-4}$} & 0.50 & \ms{$0.80$}{$\pm 0.05$} & \ms{$140$}{$\pm 83$} \\
$\times2$ & 3/3 & \ms{$2.4\mathrm{e}{-3}$}{$\pm 0.2\mathrm{e}{-3}$} & \ms{$5.5\mathrm{e}{-4}$}{$\pm 2.2\mathrm{e}{-4}$} & 0.50 & \ms{$0.79$}{$\pm 0.02$} & \ms{$243$}{$\pm 171$} \\
$\times4$ & 3/3 & \ms{$2.8\mathrm{e}{-3}$}{$\pm 0.6\mathrm{e}{-3}$} & \ms{$5.8\mathrm{e}{-4}$}{$\pm 3.2\mathrm{e}{-4}$} & 0.50 & \ms{$0.80$}{$\pm 0.02$} & \ms{$184$}{$\pm 157$} \\
\bottomrule
\end{tabular}
\end{table}

\begin{table}[t]
\centering
\caption{Per-seed results of the final runs: recovery of every target branch at every evaluated parameter value, all-branch relative $L^2$ error, and smallest branch weight. Each component recovers a different branch, so $K_{\mathrm{eff}}=K$ in every run.}
\label{tab:seeds}
\footnotesize
\setlength{\tabcolsep}{3pt}
\begin{tabular}{@{}llccc@{}}
\toprule
System & Seed & All branches & $L^2$ (all branches)\,$\downarrow$ & $\min\rho$ \\
\midrule
Bratu 1D & 0 & yes & $2.1\mathrm{e}{-3}$ & 0.500 \\
 & 1 & yes & $1.7\mathrm{e}{-3}$ & 0.500 \\
 & 2 & yes & $1.4\mathrm{e}{-3}$ & 0.500 \\
 & 3 & yes & $1.1\mathrm{e}{-3}$ & 0.500 \\
 & 4 & yes & $1.5\mathrm{e}{-3}$ & 0.500 \\
\addlinespace
Allen--Cahn & 0 & yes & $0.014$ & 0.500 \\
 & 1 & yes & $0.013$ & 0.500 \\
 & 2 & yes & $0.014$ & 0.500 \\
 & 3 & yes & $0.014$ & 0.500 \\
 & 4 & yes & $0.013$ & 0.500 \\
\addlinespace
Bratu 2D & 0 & yes & $9.8\mathrm{e}{-3}$ & 0.500 \\
 & 1 & yes & $0.011$ & 0.500 \\
 & 2 & yes & $0.011$ & 0.500 \\
 & 3 & yes & $6.6\mathrm{e}{-3}$ & 0.500 \\
 & 4 & yes & $9.2\mathrm{e}{-3}$ & 0.500 \\
\addlinespace
RB 2D & 0 & yes & $7.5\mathrm{e}{-4}$ & 0.333 \\
 & 1 & yes & $7.7\mathrm{e}{-4}$ & 0.333 \\
 & 2 & yes & $7.6\mathrm{e}{-4}$ & 0.333 \\
\addlinespace
RB 3D & 0 & yes & $0.016$ & 0.331 \\
 & 1 & yes & $0.016$ & 0.332 \\
 & 2 & yes & $0.016$ & 0.331 \\
\bottomrule
\end{tabular}
\end{table}

\section{Additional Results}\label{app:figs}

\begin{figure}[t]
\centering
\includegraphics[width=\textwidth]{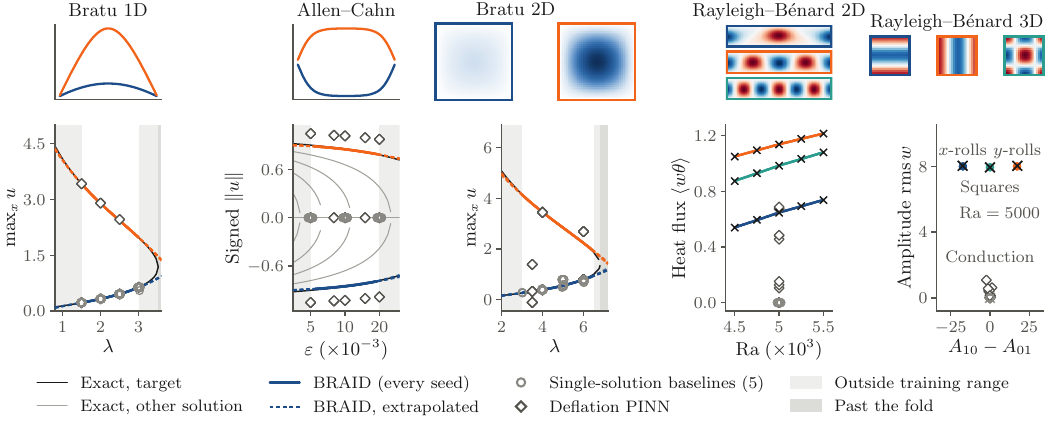}
\caption{%
\textbf{Every target branch, one model per system.} Top: \textsc{BRAID} mean field on each branch (Bratu 1D at $\lambda=2.5$, Allen--Cahn at $\varepsilon=0.01$, Bratu 2D at $\lambda=5$, Rayleigh--B\'enard at $\Ra=5000$). Bottom: one scalar summary per solution against the parameter, for every seed of \textsc{BRAID} and every baseline run.}
\label{fig:atlas}
\end{figure}

\begin{figure}[t]
\centering
\includegraphics[width=\textwidth]{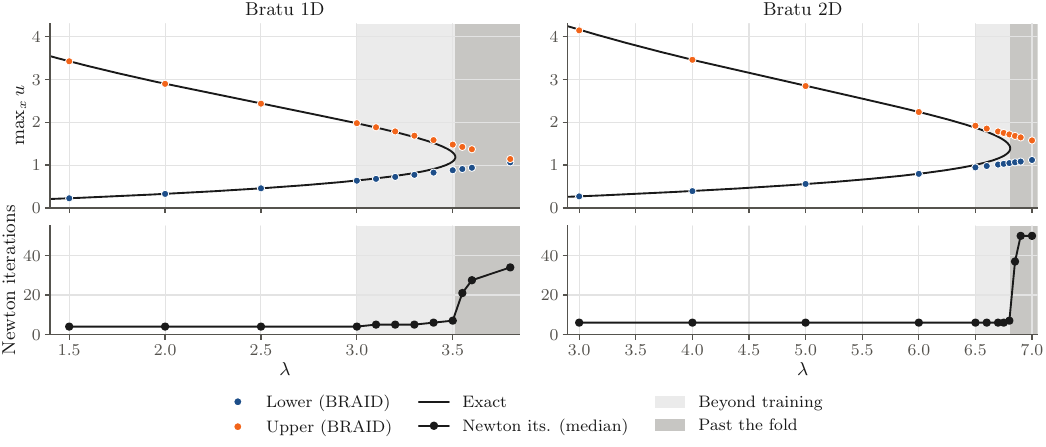}
\caption{%
\textbf{Toward and beyond the fold} (Bratu 1D and 2D). Top: exact branches and the two \textsc{BRAID} components, with shading beyond the training range (light) and past the fold, where no solution exists (dark). Bottom: median number of Newton iterations to refine the prediction, which jumps at the fold.}
\label{fig:fold}
\end{figure}

\begin{figure}[t]
\centering
\includegraphics[width=\textwidth]{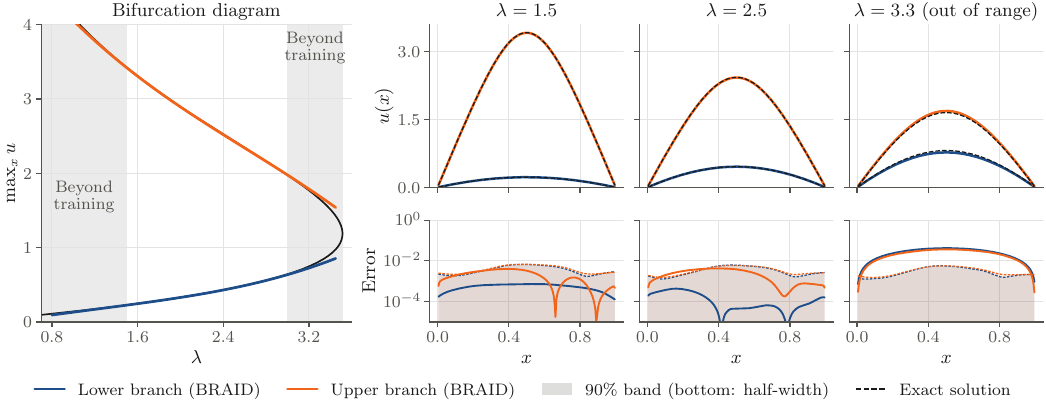}
\caption{%
\textbf{Bratu 1D branch diagram from one model.} Both branches over $\lambda\in[0.8,3.45]$, with the values outside the training range $[1.5,3.0]$ shaded. Right: fields at $\lambda=1.5$, $2.5$, and $3.3$ with 90\% bands (top) and the error of each mean against the half-width of its band (bottom, log scale). At $\lambda=3.3$, beyond the training range, the error exceeds the band.}
\label{fig:bifurcation}
\end{figure}

\begin{figure}[t]
\centering
\includegraphics[width=\textwidth]{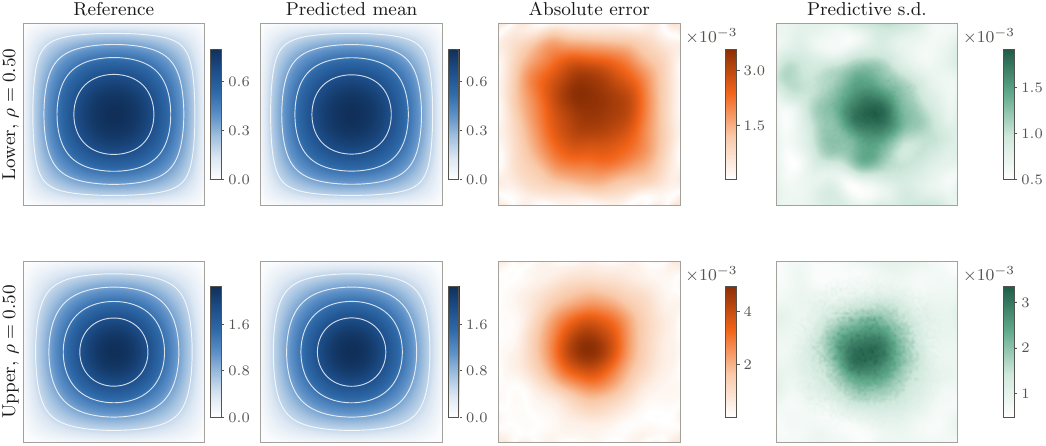}
\caption{%
\textbf{Bratu 2D at $\lambda=6.0$, near the fold.} Each row is one branch: reference, predicted mean, absolute error, and predictive standard deviation.}
\label{fig:bratu2d_fields}
\end{figure}

\begin{figure}[t]
\centering
\includegraphics[width=\textwidth]{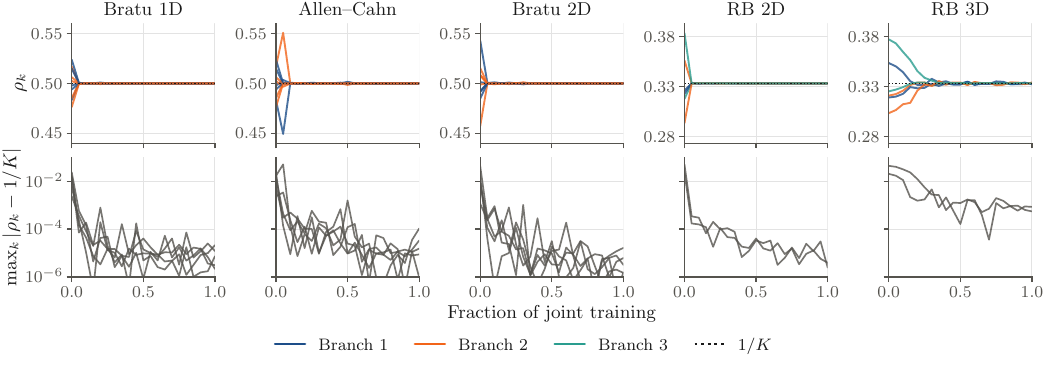}
\caption{%
\textbf{Branch weights during joint training} for every system and seed. Top: $\rho_k$, zoomed around $1/K$ (dotted). Bottom: the largest deviation from $1/K$ on a log scale. The weights settle at $1/K$ early in training, and no branch collapses.}
\label{fig:rho_hist}
\end{figure}

In this section, we collect additional figures and tables. \Cref{fig:atlas} shows every target branch of every system together with the baselines, \cref{fig:bifurcation} traces both Bratu 1D branches within and beyond the training range, and \cref{fig:fold} shows the behavior toward and beyond a fold. \Cref{tab:uq} summarizes the predictive distribution of \textsc{BRAID} on every system, \cref{tab:across-ra} reports the convection error across Rayleigh numbers, and \cref{tab:calib-common} compares calibration on the branch that every method recovers. With the fitted temperature, coverage approaches the nominal level on convection and stays somewhat below it on the other systems. On Allen--Cahn, the 90\% band covers the error at the widest interface but not in the sharpest layers (\cref{fig:allencahn}). \Cref{fig:bratu2d_fields,fig:rho_hist} show the Bratu 2D fields and the branch weights during training.

\begin{table}[tbp]
\centering
\caption{Predictive distribution of \textsc{BRAID}: 90\% coverage of the raw samples and with the held-out temperature, NLL with that temperature, and CRPS of the raw samples (mean over seeds, standard deviation below). Seeds: runs that recover every target branch.}
\label{tab:uq}
\footnotesize
\setlength{\tabcolsep}{3pt}
\begin{tabular}{@{}lccccc@{}}
\toprule
 & & \multicolumn{2}{c}{Cov.\,(0.90)} & & \\ \cmidrule(lr){3-4}
System & Seeds & Raw & Held-out & NLL\,$\downarrow$ & CRPS\,$\downarrow$ \\
\midrule
Bratu 1D & 5/5 & \ms{$0.025$}{$\pm 0.014$} & \ms{$0.78$}{$\pm 0.06$} & \ms{$1.3$}{$\pm 8.5$} & \ms{$7.8\mathrm{e}{-4}$}{$\pm 3.6\mathrm{e}{-4}$} \\
Allen--Cahn & 5/5 & \ms{$0.17$}{$\pm 0.09$} & \ms{$0.81$}{$\pm 0.03$} & \ms{$-2.0$}{$\pm 0.5$} & \ms{$7.9\mathrm{e}{-3}$}{$\pm 0.5\mathrm{e}{-3}$} \\
Bratu 2D & 5/5 & \ms{$2.3\mathrm{e}{-3}$}{$\pm 2.6\mathrm{e}{-3}$} & \ms{$0.78$}{$\pm 0.03$} & \ms{$18$}{$\pm 18$} & \ms{$4.7\mathrm{e}{-3}$}{$\pm 0.7\mathrm{e}{-3}$} \\
RB 2D & 3/3 & \ms{$0.16$}{$\pm 0.01$} & \ms{$0.92$}{$\pm 9\mathrm{e}{-4}$} & \ms{$-5.1$}{$\pm 3\mathrm{e}{-2}$} & \ms{$2.5\mathrm{e}{-3}$}{$\pm 5\mathrm{e}{-5}$} \\
RB 3D & 3/3 & \ms{$0.093$}{$\pm 0.001$} & \ms{$0.91$}{$\pm 4\mathrm{e}{-3}$} & \ms{$-1.7$}{$\pm 2\mathrm{e}{-2}$} & \ms{$0.055$}{$\pm 3\mathrm{e}{-5}$} \\
\bottomrule
\end{tabular}
\end{table}

\begin{table}[t]
\centering
\caption{Rayleigh--B\'enard: relative $L^2$ error of the network mean at five Rayleigh numbers (mean over three seeds, standard deviation below). Columns marked $\dagger$ were never solved during training.}
\label{tab:across-ra}
\footnotesize
\setlength{\tabcolsep}{4pt}
\begin{tabular}{@{}lccccc@{}}
\toprule
State & 4500 & 4750$^\dagger$ & 5000 & 5250$^\dagger$ & 5500 \\
\midrule
2D, 1 roll & \ms{$9.7\mathrm{e}{-4}$}{$\pm 0.5\mathrm{e}{-4}$} & \ms{$1.8\mathrm{e}{-3}$}{$\pm 3\mathrm{e}{-5}$} & \ms{$7.6\mathrm{e}{-4}$}{$\pm 0.5\mathrm{e}{-4}$} & \ms{$8.5\mathrm{e}{-4}$}{$\pm 0.3\mathrm{e}{-4}$} & \ms{$6.1\mathrm{e}{-4}$}{$\pm 0.3\mathrm{e}{-4}$} \\
2D, 2 rolls & \ms{$4.9\mathrm{e}{-4}$}{$\pm 0.2\mathrm{e}{-4}$} & \ms{$4.1\mathrm{e}{-4}$}{$\pm 0.2\mathrm{e}{-4}$} & \ms{$3.7\mathrm{e}{-4}$}{$\pm 0.3\mathrm{e}{-4}$} & \ms{$2.6\mathrm{e}{-4}$}{$\pm 0.3\mathrm{e}{-4}$} & \ms{$3.0\mathrm{e}{-4}$}{$\pm 0.3\mathrm{e}{-4}$} \\
2D, 3 rolls & \ms{$8.1\mathrm{e}{-4}$}{$\pm 0.5\mathrm{e}{-4}$} & \ms{$8.1\mathrm{e}{-4}$}{$\pm 0.2\mathrm{e}{-4}$} & \ms{$8.0\mathrm{e}{-4}$}{$\pm 0.2\mathrm{e}{-4}$} & \ms{$9.8\mathrm{e}{-4}$}{$\pm 0.1\mathrm{e}{-4}$} & \ms{$1.2\mathrm{e}{-3}$}{$\pm 9\mathrm{e}{-6}$} \\
3D, rolls ($x$, $y$) & \ms{$4.3\mathrm{e}{-3}$}{$\pm 3\mathrm{e}{-5}$} & \ms{$5.4\mathrm{e}{-3}$}{$\pm 1\mathrm{e}{-5}$} & \ms{$8.2\mathrm{e}{-3}$}{$\pm 2\mathrm{e}{-5}$} & \ms{$0.015$}{$\pm 3\mathrm{e}{-5}$} & \ms{$0.021$}{$\pm 3\mathrm{e}{-5}$} \\
3D, square cells & \ms{$0.024$}{$\pm 3\mathrm{e}{-5}$} & \ms{$0.025$}{$\pm 7\mathrm{e}{-6}$} & \ms{$0.026$}{$\pm 2\mathrm{e}{-5}$} & \ms{$0.029$}{$\pm 9\mathrm{e}{-6}$} & \ms{$0.031$}{$\pm 1\mathrm{e}{-5}$} \\
\bottomrule
\end{tabular}
\end{table}

\begin{table}[t]
\centering
\caption{Calibration on the lower Bratu branch, which every method recovers: 90\% coverage and NLL with the held-out temperature. Bold: best (coverage closest to $0.90$, lowest NLL); underline: second best. n/a: run at one parameter value only.}
\label{tab:calib-common}
\footnotesize
\setlength{\tabcolsep}{4pt}
\begin{tabular}{@{}lcccc@{}}
\toprule
& \multicolumn{2}{c}{Bratu 1D, lower} & \multicolumn{2}{c}{Bratu 2D, lower} \\ \cmidrule(lr){2-3} \cmidrule(lr){4-5}
Method & Cov.\,(0.90) & NLL\,$\downarrow$ & Cov.\,(0.90) & NLL\,$\downarrow$ \\
\midrule
PINN ensemble & 1.00 & $\bm{-10.0}$ & n/a & n/a \\
MC-Dropout & 1.00 & $-1.1$ & 0.99 & $-1.5$ \\
Deep ensemble & \underline{0.99} & \underline{$-9.7$} & \underline{0.94} & $-1.4$ \\
Laplace-PINN & 1.00 & $-1.4$ & 1.00 & \underline{$-1.6$} \\
PI-FNO & \textbf{0.91} & $-4.3$ & \textbf{0.90} & $\bm{-2.6}$ \\
\midrule
\textsc{BRAID} (ours) & \ms{$0.73$}{$\pm 0.06$} & \ms{$6.8$}{$\pm 10.4$} & \ms{$0.75$}{$\pm 0.07$} & \ms{$47$}{$\pm 50$} \\
\bottomrule
\end{tabular}
\end{table}

\clearpage
\section{Limitations}\label{app:limitations}

In this section, we expand on the limitations summarized in \cref{sec:conclusion}.

\begin{itemize}[leftmargin=*,nosep]
\item \textbf{Number of branches.} The number of components $K$ is a hyperparameter. When $K$ exceeds the number of target branches, the surplus components duplicate a branch or settle on another exact solution, such as the trivial Allen--Cahn solution, and merging components with nearly equal means recovers the effective count (\cref{app:ablation}). Problems with many or unknown branches may require hierarchical or nonparametric branch priors.
\item \textbf{Initial guesses.} As with Newton's method and deflation, the components need distinct initial guesses, although these can be generic and inaccurate. With identical initial guesses, all components settle on the same branch (\cref{tab:ablation}).
\item \textbf{Per-branch accuracy.} On the single branch that they recover, PINN ensembles reach a lower error than the network output of \textsc{BRAID}. The strength of \textsc{BRAID} is recovering every target branch with one amortized model, and a Newton refinement of its means reaches solver accuracy (\cref{app:refinement}).
\item \textbf{Uncertainty.} The raw spread of the network is too narrow, so coverage relies on one temperature fitted on held-out parameter values, and the error estimate of the refined field is the more reliable measure of accuracy.
\item \textbf{Extrapolation.} Beyond its training range, the network extrapolates smoothly, including past a fold where no solution exists. A Newton refinement detects the fold through a sharp increase in its iteration count (\cref{fig:fold}).
\item \textbf{Scope.} All systems are steady, and the convection experiments are close to onset. Time-dependent bifurcations, regimes where branches appear, disappear, or exchange stability, and strongly supercritical convection remain untested. The bridge objective could also be tightened with Schr\"odinger-bridge bounds.
\end{itemize}

\section{Notation Reference}\label{app:notation}

\begin{table}[h]
\caption{Notation.}\label{tab:notation}\centering\small
\begin{tabular}{@{}lll@{}}
\toprule
\textbf{Symbol} & \textbf{Description} & \textbf{Space}\\
\midrule
$\veta$ & PDE parameters & $\R^p$\\
$b$ & Discrete branch latent & $\{1,\dots,K\}$\\
$\bm{\pi}_0$ & Branch prior probabilities & $\Delta^{K-1}$\\
$\bm{\rho}_\psi(\veta)$ & Branch posterior probabilities & $\Delta^{K-1}$\\
$\kappa$ & Kernel of the latent GP & ---\\
$\vv$ & Whitened inducing variables & $\R^{Md_h}$\\
$\va$ & Inducing outputs (unwhitened) & $\R^{Md_h}$\\
$\mK_{ZZ}$ & Kernel Gram matrix at inducing locations & $\R^{M\times M}$\\
$\mL$ & Cholesky factor of $\mK_{ZZ}$ (with jitter) & $\R^{M\times M}$\\
$h(\veta,b)$ & GP latent function value & $\R^{d_h}$\\
$\vw$ & Spectral decoder weights & $\R^{\Dtotal}$\\
$\mB$, $\mathbf{B}_b$ & Branch-bias matrix and its row for branch $b$ & $\R^{K\times\Dtotal}$, $\R^{\Dtotal}$\\
$u(\vx;\veta,b)$ & PDE solution field & $\R^{d_u}$\\
$\mathcal{R}[u;\veta]$, $\mathcal{B}[u;\veta]$ & PDE residual and boundary operators & ---\\
$E_\beta(u;\veta)$ & Physics energy $\tfrac{\beta}{2}\norm{\mathcal{R}}^2 + \tfrac{\gamma}{2}\norm{\mathcal{B}}^2$ & $\R_{\geq 0}$\\
$\beta,\gamma$ & Inverse temperatures of the physics potential & $\R_{>0}$\\
$\pi_\beta$ & Gibbs target measure & ---\\
$Z_\beta(\theta,\veta)$ & Partition function of $\pi_\beta$ & $\R_{>0}$\\
$s_\phi(V_t,t;\veta,b)$ & Learned score network & $\R^{Md_h}\to\R^{Md_h}$\\
$Q_\phi$, $P_{\mathrm{ref}}$ & Path measures of the learned and reference SDEs & $C([0,1],\R^{Md_h})$\\
$r$ & Reference OU rate & $\R_{>0}$\\
$N_{\mathrm{sde}}$ & Number of bridge steps & $\mathbb{N}$\\
$w_{\mathrm{kl}}$, $\lambda_{\mathrm{ent}}$ & KL and entropy weights & $\R_{\geq 0}$\\
$\lambda_{\mathrm{floor}}$ & Floor of the entropy weight & $\R_{>0}$\\
$\mathcal{U}_k$ & Neighborhood of the $k$-th solution & ---\\
$\delta(\veta)$ & Residual separation outside the neighborhoods & $\R_{\geq 0}$\\
$\mathbf{H}_k$ & Energy Hessian at the $k$-th solution & ---\\
$\rho_k^{*}$ & Limiting branch weights & $[0,1]$\\
$\varepsilon_\phi$ & Approximation error of the bridge family in TV & $[0,1]$\\
$\Delta_\phi$ & Bound on the bridge gap & $\R_{\geq 0}$\\
$K_{\mathrm{eff}}$ & Number of components after merging & $\{1,\dots,K\}$\\
$\tau$ & Temperature applied to the predictive spread & $\R_{\geq 1}$\\
\bottomrule
\end{tabular}
\end{table}

\end{document}